\documentclass[11pt]{article}
\usepackage[margin=1in]{geometry}
\usepackage{microtype}
\usepackage{amsmath,amssymb,amsthm}
\usepackage{booktabs}

\usepackage{xcolor}
\usepackage{tikz}
\usetikzlibrary{arrows.meta,calc,positioning}
\usepackage[numbers,sort&compress]{natbib}
\usepackage{hyperref}
\hypersetup{colorlinks=true,linkcolor=blue!50!black,citecolor=blue!50!black,urlcolor=blue!50!black}

\newcommand{\C}{\mathbb{C}}
\newcommand{\R}{\mathbb{R}}
\newcommand{\tr}{\operatorname{tr}}

\newcommand{\inner}[2]{\langle #1, #2 \rangle}
\newcommand{\code}[1]{\texttt{#1}}
\DeclareMathOperator*{\softmax}{softmax}

\newtheorem{proposition}{Proposition}
\newtheorem{corollary}{Corollary}
\newtheorem{remark}{Remark}

\title{\bf Born Attention is Linear:\\[2pt]
\large Exact Sub-Quadratic Attention and Constant-State Inference\\ from Quantum Measurement}

\author{Marcel Crasmaru\\ \small \texttt{crasmarum@gmail.com}}
\date{\today}

\begin{document}
\maketitle

\begin{abstract}
Softmax self-attention costs $O(T^2)$ in the sequence length $T$ because the exponential kernel has
no finite-dimensional feature map, so linear-time variants approximate it. We observe that
\emph{Born-rule attention}, whose weights are quantum-measurement probabilities
$a_{kj}\propto|\langle Q_k,K_j\rangle|^2$ over complex queries and keys, is an exact finite
kernel with the rank-one density-matrix feature map $\rho_x=xx^{\dagger}$, since
$|\langle Q_k,K_j\rangle|^2=\operatorname{tr}(\rho_{Q_k}\rho_{K_j})$. As the complex degree-two case
of polynomial-kernel linear attention it admits an exact $O(Td^2)$ causal recurrence and
constant-state decoding ($d^2(d_v{+}1)$ reals per head with $d_v$ the real value width, independent of $T$), and it keeps rotary
positions exactly. For GPT-2's head
geometry ($64$ real channels paired into $d{=}32$ complex) the feature dimension is $d^2{=}1024$.
Measured on an A100, compiled constant-state decoding runs from $6.4$~MB per layer at $0.12$~ms per
token at any length, against a $3.2$~GB FlashAttention-2 cache at $2.26$~ms per token at $1$M
tokens; unfused prefill overtakes FlashAttention-2 between $64$k and $128$k tokens ($11\times$ at
$1$M), and a fused form (Triton feature lift plus a chunkwise linear-attention kernel) between $16$k
and $32$k ($4\times$ at $128$k), reaching training parity at $64$k. The linear and quadratic forms are two implementations of one operator; whether that operator
matches softmax is a separate modeling question, answered here only at small scale: the $p{=}1$
operator bolted into a real-valued GPT trails softmax by
$0.12$ nats at context $1$k and $0.77$ at $16$k (attention dilution; a decay kept exactly in the $d^2$
state restores the $0.12$ gap at $16$k, and $p{=}2$ sharpening with decay recovers $74\%$ of the $1$k
gap), whereas inside a fully complex residual stream it matches softmax at $1$k and keeps a quarter of
the real-stream gap at $4$k; gated linear attention beats both there. At $128$k context on PG-19 the
variable that matters is forgetting: plain Born dilutes, Born with a fixed decay carried in its state is
$0.32$ nats ahead of softmax and within $0.04$ of gated linear attention, which stays $1.8\times$
faster. Streamed with their constant state over the PG-19 test partition in $5$M-byte windows, two
$4$M-complex-parameter byte models of the source framework score $1.66$ (linear Born with decay) and
$1.70$ (gated) bits per byte where a $350$M-parameter hierarchical Mamba--Transformer stack built for that
window reports $2.45$.
\end{abstract}

\section{Introduction}
\label{sec:intro}
Self-attention is the dominant cost of a Transformer at long context: its score matrix
$S=QK^{\top}\in\R^{T\times T}$ is quadratic in the sequence length $T$. The normalization is a
$\softmax$, an exponential kernel $k(q,k)=\exp(\langle q,k\rangle/\sqrt d)$ with no
finite-dimensional feature map, so the exact operator cannot be computed below quadratic cost.
Sub-quadratic variants of softmax attention
\cite{katharopoulos2020transformers,choromanski2021performers,peng2021rfa,qin2022cosformer}
replace $\exp$ with a finite or random feature map and compute an approximation. FlashAttention
\cite{dao2022flashattention} keeps the exact kernel and reduces memory traffic; its compute stays
$O(T^2)$.

We study an attention operator for which exactness and sub-quadratic cost are compatible.
\emph{Born-rule attention} replaces the softmax of real logits with a measurement rule over
complex-valued queries and keys: the unnormalized weight that position $k$ assigns to position $j$
is the squared magnitude of their Hermitian inner product, $s_{kj}=|\langle Q_k,K_j\rangle|^2$,
normalized to a probability distribution by its row sum. The operator was introduced as a content
mixer in the complex-valued deep-learning framework of \citet{crasmaru2026cnet}. Its
linear-attention reading is not new: polynomial-kernel attention has an exact finite feature map and
is exactly linearizable~\cite{polysketch}, and the second-order case has an exact constant-state
causal recurrence~\cite{hla}. Two things are open. The first is empirical: whether the complex,
phase-sensitive form matches softmax when trained, given that the real degree-two kernel degrades
at scale~\cite{polysketch}. The second is a characterization of the operator in terms of density
matrices. Both are pursued here.

The key fact is short. Let $\rho_x=xx^{\dagger}$ be the rank-one density matrix of the complex
state $x\in\C^{d}$. Then
\begin{equation}
s_{kj}=|\langle Q_k,K_j\rangle|^2=\big|Q_k^{\dagger}K_j\big|^2
=\tr\!\big(Q_kQ_k^{\dagger}\,K_jK_j^{\dagger}\big)=\inner{\rho_{Q_k}}{\rho_{K_j}}_F,
\label{eq:kernel}
\end{equation}
so the Born score is a linear inner product of the features $\phi(x)=\rho_x$ in the
$d^2$-dimensional real space of Hermitian matrices. The Born normalization divides by the row sum,
which is linear in the scores. Born attention is therefore a linear
attention~\cite{katharopoulos2020transformers,polysketch,hla} with the explicit feature map
$\phi(x)=xx^{\dagger}$: every query and key is lifted from a $d$-dimensional complex vector to its
$d\times d$ density matrix, and in that space the Born score is the inner product
$\tr(\rho_{Q}\rho_{K})$. Read physically, $\tr(\rho_{Q}\rho_{K})$ is the Born-rule overlap of two
states. Read computationally, it is a linear kernel whose sums over keys can be reassociated into a
running state.

\paragraph{What the physical reading adds.} Three facts from quantum mechanics are used, and all
three are ordinary linear algebra: states are complex vectors, probabilities are squared magnitudes,
and complex components interfere. Nothing else carries over. There are no qubits, no quantum
hardware and no quantum speedup, and the feature space has $d^2$ dimensions. The reading does three
things for this paper. First, it names the objects. $\rho_x=xx^{\dagger}$ is the outer product of a
token with its own conjugate, the table of all pairwise channel products. The sum of the keys'
density matrices, $\boldsymbol{\rho}_{\mathrm{ctx}}=\sum_jK_jK_j^{\dagger}$, is, for unit keys and
up to a factor $1/k$, the mixed state of the context, and the attention denominator
$Q^{\dagger}\boldsymbol{\rho}_{\mathrm{ctx}}Q=\tr(\rho_Q\boldsymbol{\rho}_{\mathrm{ctx}})$ is the
overlap between the query and that mixed state (Remark~1 states the normalization this requires).
In engineering terms this is a running Gram matrix of the keys with a value-weighted twin, read by
a quadratic form, in place of a cache that grows with $T$. Second, it explains why rotary positions
are native. A complex inner product $\sum_m Q_m\overline{K_m}$ adds channels as two-dimensional
arrows, so channels cancel or reinforce according to their relative phase; RoPE is a phase rotation,
and $|\cdot|^2$ is invariant to a global phase and sensitive to relative phase between channels
(Remark~\ref{rem:rope}). The real squared dot product $(q\!\cdot\!k)^2$ is sign-invariant and has no
interference. Third, it predicts failure modes and their fixes, which \S\ref{sec:exp} tests. A
measurement is defined on unit states, so unnormalized keys could let $\lVert K_j\rVert^2$ dominate
a linearly normalized score; unit-normalizing $Q,K$ makes $a_{kj}$ a bounded overlap. A long context
flattens $\boldsymbol{\rho}_{\mathrm{ctx}}$ toward the maximally mixed state, which is attention
dilution; an exponential decay $\boldsymbol{\rho}_k=\gamma\boldsymbol{\rho}_{k-1}+K_kK_k^{\dagger}$
damps it and keeps the exact linear form. A power $|\langle\hat Q,\hat K\rangle|^{2p}$ concentrates
the weights on the best-matching keys, the role inverse temperature plays for softmax, at the price
of a $\rho^{\otimes p}$ state. Table~\ref{tab:mech} reports what each of these did. Softmax is a
different physical analogy for the same job, a Boltzmann distribution over energies. Two Born rules
appear in the source framework, Born attention and a Born output head $p_v=|z_v|^2/\sum|z|^2$; this
paper concerns the former. Whether Born attention is better than softmax is not decided by the
analogy; it is decided empirically in \S\ref{sec:exp}.

\paragraph{Contributions.} The linear-attention theory below is not new: it specializes
polynomial-kernel linear attention~\cite{polysketch} and higher-order linear attention~\cite{hla} to
the complex, degree-two case. The contributions are:
\begin{itemize}
\item \textbf{A density-matrix characterization (\S\ref{sec:linear}).} Born-rule attention is exactly
linear attention with the rank-one density-matrix feature map $\phi(x)=xx^{\dagger}$, so that
$|\langle Q,K\rangle|^2=\tr(\phi(Q)\phi(K))$; the quantum-measurement reading and the
finite-kernel reading are the same statement. It inherits an exact $O(Td^2)$ linear form and
constant-state, $O(d^2)$, autoregressive decoding.
\item \textbf{An empirical benchmark (\S\ref{sec:exp}).} A controlled, parameter-matched comparison
of the exact complex Born operator against softmax at language-model scale. We did not find this
comparison in the literature, and its outcome was not predictable from existing results: the real
degree-two kernel $(q\!\cdot\!k)^2$ degrades at scale (softmax parity needs degree
$\ge 4$)~\cite{polysketch}, real squared attention has otherwise been validated only on synthetic
tasks~\cite{expressiveattention}, and complex attention has been benchmarked with a cosine
(real-part) score rather than the squared magnitude~\cite{phasecoherent}. If the complex,
phase-sensitive form reaches parity where the real degree-two form does not, phase is the plausible
reason.
\item \textbf{Complexity and the GPT-2 crossover (\S\ref{sec:complexity}).} The FLOP comparison and
the crossover $T^\star\approx d^2$, specialized to GPT-2 (a $64$-real-channel head is $d{=}32$
complex, so $T^\star=d^2=1024$, the native context), including where attention dominates the layer
cost.
\item \textbf{Practice (\S\ref{sec:practice}).} Feature-dimension growth, low-rank and
random-feature compression, and numerical stability of the linear form.
\end{itemize}
The empirical study (\S\ref{sec:exp}) reports only measured numbers.

\section{Background}
\paragraph{Softmax and linear attention.}
With queries, keys, values $Q,K,V\in\R^{T\times d_h}$ (per head, $d_h$ real channels), softmax
attention computes $O=\softmax\!\big(QK^{\top}/\sqrt{d_h}\big)V$. Linear attention
\cite{katharopoulos2020transformers} replaces the softmax kernel $\exp(\langle q,k\rangle)$ by a
nonnegative feature map $\psi$ so that $k(q,k)\approx\psi(q)^{\top}\psi(k)$, and then exploits
associativity:
$O_k=\big(\psi(Q_k)^{\top}\sum_{j}\psi(K_j)V_j^{\top}\big)/\big(\psi(Q_k)^{\top}\sum_j\psi(K_j)\big)$,
which is $O(T)$ in sequence length and, in the causal case, a recurrence. Performers
\cite{choromanski2021performers} and random-feature attention \cite{peng2021rfa} choose $\psi$ so
that $\psi(q)^{\top}\psi(k)$ approximates $\exp$; the approximation is unavoidable because $\exp$ has
no exact finite feature map.

\paragraph{Born-rule attention.}
Let queries and keys be complex, $Q,K\in\C^{T\times d}$ (in practice obtained by pairing adjacent
real channels, optionally with a rotary phase \cite{su2021roformer} applied to $Q,K$). Born
attention defines, causally,
\begin{equation}
s_{kj}=|\langle Q_k,K_j\rangle|^2=\big|\textstyle\sum_{c} Q_{kc}\overline{K_{jc}}\big|^2,\qquad
a_{kj}=\frac{s_{kj}}{\sum_{j'\le k}s_{kj'}+\varepsilon},\qquad
O_k=\sum_{j\le k}a_{kj}V_j,
\label{eq:born}
\end{equation}
the $k$-th row being the normalized squared overlaps of the state $Q_k$ with the keys
$\{K_j\}_{j\le k}$ (a Born-rule measurement distribution when the keys form an orthonormal set; in
general a measurement-like distribution). Since $s_{kj}\ge 0$ by construction, no max-subtraction or
exponentiation is needed; the normalization is a division by the row sum.

\section{Born Attention is Linear Attention}
\label{sec:linear}
\begin{figure}[t]
\centering
\begin{tikzpicture}[font=\footnotesize,>={Stealth[length=1.3mm]},
    blk/.style={draw=gray!60,rounded corners=2pt,minimum width=24mm,minimum height=5.5mm,align=center,inner sep=1.5pt,fill=blue!5},
    repl/.style={blk,fill=orange!12,draw=orange!55!black,dashed},
    diff/.style={blk,fill=teal!16,draw=teal!55!black,very thick},
    lin/.style={blk,fill=violet!12,draw=violet!60!black,very thick},
    io/.style={align=center,font=\footnotesize},
    ttl/.style={font=\footnotesize\bfseries,align=center},
    ar/.style={->,gray!55!black,line width=0.4pt}]
  \def\dx{4.8}
  \def\dxx{10.8}
  \node[io] (Lin) at (0,0) {$Q, K, V \in \R^{T\times d_h}$};
  \node[blk,above=3.5mm of Lin] (L1) {MatMul $QK^{\!\top}$ ($T{\times}T$)};
  \node[repl,above=3mm of L1]   (L2) {Scale $/\sqrt{d_h}$};
  \node[blk,above=3mm of L2]    (L3) {Causal mask $j\!\le\!k$};
  \node[repl,above=3mm of L3]   (L4) {SoftMax ($\exp$)};
  \node[blk,above=3mm of L4]    (L5) {MatMul $\cdot\,V$};
  \node[io,above=3.5mm of L5]   (Lout) {Output $O_k$};
  \node[ttl,above=1.5mm of Lout] {Softmax Attention\\{\scriptsize $O(T^2 d)$, no finite $\psi$}};
  \foreach \a/\b in {Lin/L1,L1/L2,L2/L3,L3/L4,L4/L5,L5/Lout}\draw[ar](\a)--(\b);
  \node[io] (Rin) at (\dx,0) {$Q, K \in \C^{T\times d},\ V$};
  \node[blk,above=3.5mm of Rin] (R1) {Sesquilinear $QK^{\mathsf H}$ ($T{\times}T$)};
  \node[diff,above=3mm of R1]   (R2) {$s_{kj}=|\langle Q_k,K_j\rangle|^2$};
  \node[blk,above=3mm of R2]    (R3) {Causal mask $j\!\le\!k$};
  \node[diff,above=3mm of R3]   (R4) {Sum-norm $s_{kj}/\!\sum_{j'\le k}s_{kj'}$};
  \node[blk,above=3mm of R4]    (R5) {MatMul $\cdot\,V$};
  \node[io,above=3.5mm of R5]   (Rout) {Output $O_k$};
  \node[ttl,above=1.5mm of Rout] {Quadratic Born\\{\scriptsize $O(T^2 d)$ ($T < d^2$)}};
  \foreach \a/\b in {Rin/R1,R1/R2,R2/R3,R3/R4,R4/R5,R5/Rout}\draw[ar](\a)--(\b);
  \node[io] (Min) at (\dxx,0) {$Q_k, K_k \in \C^{d},\ V_k$};
  \node[lin,above=3.5mm of Min] (M1) {Density map $\rho_x = xx^{\dagger}$\\{\scriptsize $c(x)\in\R^{d^2}$ ($d^2{=}1024$)}};
  \node[lin,above=3.5mm of M1]  (M2) {Prefix state update ($j\!\le\!k$)\\{\scriptsize $Z_k \mathrel{+}= c(K_k),\ M_k \mathrel{+}= c(K_k)V_k^{\!\top}$}};
  \node[lin,above=3.5mm of M2]  (M3) {Linear readout\\{\scriptsize $O_k = \dfrac{c(Q_k)^{\!\top} M_k}{c(Q_k)^{\!\top} Z_k + \varepsilon}$}};
  \node[io,above=3.5mm of M3]   (Mout) {Output $O_k$};
  \node[ttl,above=1.5mm of Mout] {Exact Linear Born\\{\scriptsize $O(T d^2)$, $O(d^2)$ state}};
  \foreach \a/\b in {Min/M1,M1/M2,M2/M3,M3/Mout}\draw[ar](\a)--(\b);
  \foreach \i in {1,3,5}\draw[dashed,gray!40] (L\i.east)--(R\i.west);
  \draw[dashed,teal!60!black] (L2.east)--(R2.west);
  \draw[dashed,teal!60!black] (L4.east)--(R4.west);
  \draw[<->,violet!70!black,thick] ($(R2.east)+(0.08,0)$) -- node[above,font=\scriptsize,align=center]{$\tr(\rho_{Q_k}\rho_{K_j})$\\{\tiny\bf exact}} ($(M1.west)+(-0.08,0.15)$);
  \draw[<->,violet!70!black,thick] ($(R4.east)+(0.08,0)$) -- node[above,font=\scriptsize,align=center]{associativity\\{\tiny\bf Prop.~1}} ($(M3.west)+(-0.08,0)$);
\end{tikzpicture}
\caption{\textbf{From softmax attention to quadratic and exact-linear Born attention.}
\textbf{Left:} Standard softmax attention ($O(T^2 d)$) uses an exponential kernel
$\exp(q^{\!\top}k/\sqrt{d_h})$ with no finite-dimensional feature map.
\textbf{Center:} Born-rule attention~\cite{crasmaru2026cnet} replaces scaling and $\exp$ with the
squared complex inner product $s_{kj}=|\langle Q_k,K_j\rangle|^2$ and linear sum-normalization (teal).
\textbf{Right:} Because $|\langle Q_k,K_j\rangle|^2 = \tr(\rho_{Q_k}\rho_{K_j})$ with rank-one density
matrix $\rho_x = xx^{\dagger}$ ($d^2=1024$ real features for $d=32$), the quadratic and
linear/recurrent forms are \emph{algebraically identical} (Proposition~1, violet), yielding exact
$O(Td^2)$ complexity and a constant-size decoding state $(Z_k,M_k)$ independent of $T$ (Corollary~1).}
\label{fig:born_linear_bridge}
\end{figure}
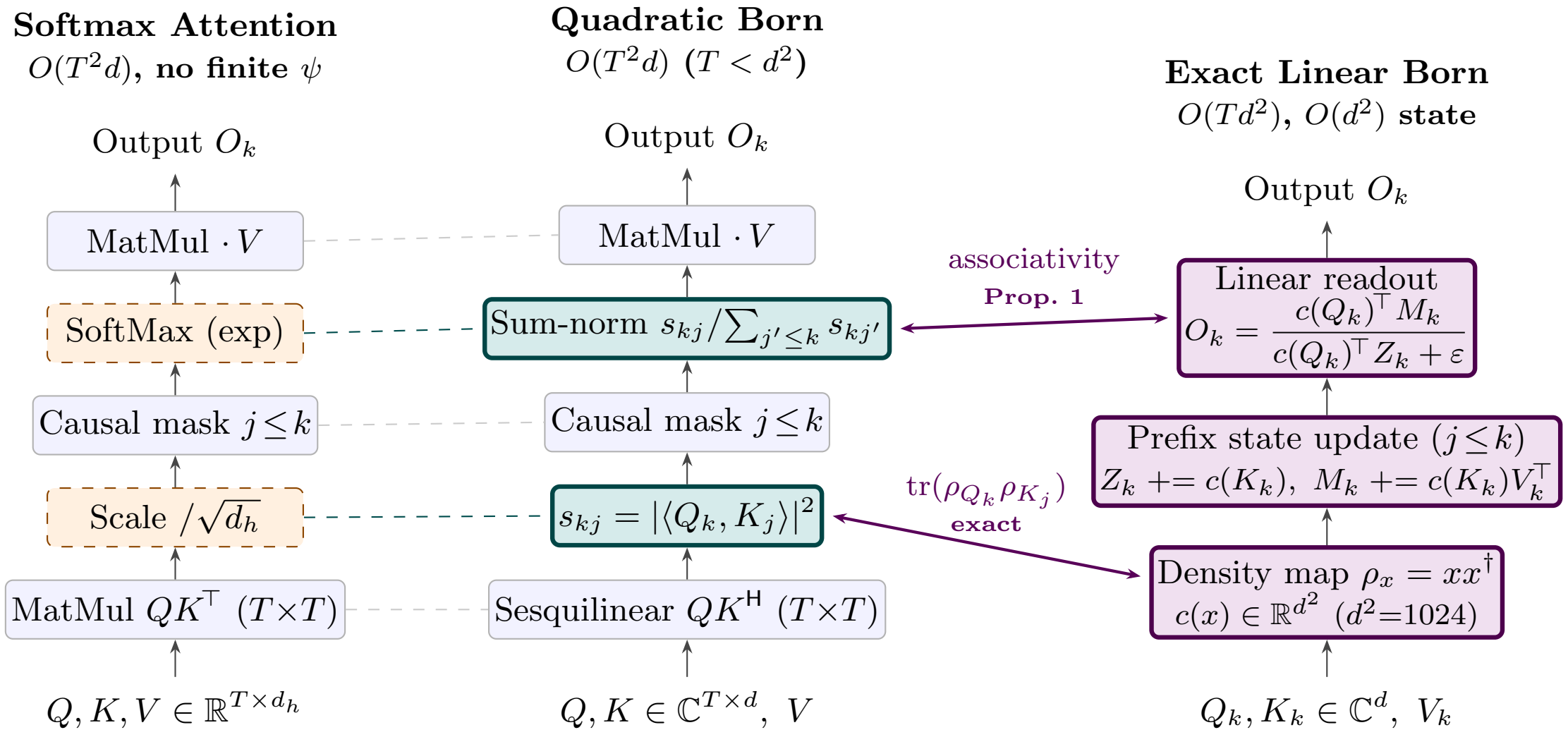

Figure~\ref{fig:born_linear_bridge} summarizes this section: the Born score (left, center) factors
through the density matrix (right) into an exact linear recurrence.

\paragraph{Density-matrix feature map.}
For $x\in\C^{d}$ let $\phi(x)=\rho_x=xx^{\dagger}$, a $d\times d$ Hermitian matrix. Equip Hermitian
matrices with the (real) Frobenius inner product $\inner{A}{B}_F=\tr(A^{\dagger}B)=\tr(AB)$. Then
Eq.~\eqref{eq:kernel} states $s_{kj}=\inner{\phi(Q_k)}{\phi(K_j)}_F$: the Born score is a real linear
inner product of the density-matrix features. Choosing any real orthonormal basis $\{H_a\}_{a=1}^{d^2}$
of the Hermitian matrices gives an explicit real feature vector $c(x)\in\R^{d^2}$ with
$c_a(x)=\tr(H_a xx^{\dagger})=x^{\dagger}H_a x$, and $s_{kj}=\inner{c(Q_k)}{c(K_j)}$. By Hermitian
symmetry the feature has exactly $d^2$ real degrees of freedom.

\paragraph{Exact linear (causal) form.}
Define the prefix state, for $k=1,\dots,T$,
\begin{equation}
Z_k=\sum_{j\le k}c(K_j)\in\R^{d^2},\qquad
M_k=\sum_{j\le k}c(K_j)\,V_j^{\top}\in\R^{d^2\times d_v},
\end{equation}
(the vectorized real feature $c(\cdot)$). Then, directly from Eq.~\eqref{eq:born},
\begin{equation}
\boxed{\;O_k=\frac{c(Q_k)^{\top}M_k}{\,c(Q_k)^{\top}Z_k+\varepsilon\,}\;}
\label{eq:linear}
\end{equation}
because $\sum_{j\le k}s_{kj}V_j=\sum_{j\le k}\inner{c(Q_k)}{c(K_j)}V_j=c(Q_k)^{\top}M_k$ and
$\sum_{j\le k}s_{kj}=c(Q_k)^{\top}Z_k$. The states satisfy the recurrence
$Z_k=Z_{k-1}+c(K_k)$, $M_k=M_{k-1}+c(K_k)V_k^{\top}$.

\begin{proposition}[Exactness]
For every $k$, the output $O_k$ of Eq.~\eqref{eq:linear} equals the output of the quadratic Born
attention Eq.~\eqref{eq:born} exactly (identical up to floating-point summation order), with no
approximation of the kernel.
\end{proposition}
\begin{proof}
Immediate from the linearity of the sums over $j$ and the identity
$s_{kj}=\inner{c(Q_k)}{c(K_j)}$ of Eq.~\eqref{eq:kernel}; no feature-map approximation is introduced.
\end{proof}

\begin{corollary}[Constant-state streaming inference]
Autoregressive decoding maintains the fixed-size state $(Z_k,M_k)$ of $d^2+d^2 d_v$ reals, updated in
$O(d^2 d_v)$ per step, and emits $O_k$ via Eq.~\eqref{eq:linear}. The state size is independent of
the context length $T$: Born attention decodes with no key/value cache that grows with context.
\end{corollary}

\begin{remark}[The state is a mixed-state density operator; no basis needed]
One need not materialize a basis $\{H_a\}$. Keeping the complex matrices, let
$\boldsymbol{\rho}_k=\sum_{j\le k}K_jK_j^{\dagger}\in\C^{d\times d}$ and
$\mathcal{M}_k=\sum_{j\le k}(K_jK_j^{\dagger})\otimes V_j$. Then
$\sum_{j\le k}|\langle Q_k,K_j\rangle|^2=Q_k^{\dagger}\boldsymbol{\rho}_kQ_k$ and
$\sum_{j\le k}|\langle Q_k,K_j\rangle|^2V_j=\mathcal{M}_k(Q_k^{\dagger},Q_k,\cdot)$, so a matrix--vector
product and a contraction suffice. When keys are unit-normalized, $\tfrac1k\boldsymbol{\rho}_k$ is the
\emph{mixed-state density operator} of the context $\{K_1,\dots,K_k\}$, and the denominator
$Q_k^{\dagger}\boldsymbol{\rho}_kQ_k=\tr(\rho_{Q_k}\boldsymbol{\rho}_k)$ is the quantum fidelity between
the pure query state and that mixed context state, provided both are normalized: the query to unit
norm and the context sum to unit trace. Linear Born attention thus replaces the key/value cache with
a $d\times d$ density operator (plus a $d\times d\times d_v$ value tensor) that summarizes the history.
\end{remark}

\begin{remark}[Why softmax cannot do this]
The softmax kernel $\exp(\langle q,k\rangle)$ has no finite-dimensional feature map, so no exact
$Z_k,M_k$ of finite size exist; linear-time softmax variants approximate $\exp$ by a chosen
$\psi$. Born's kernel is a degree-two polynomial in $(Q,\bar Q)$ and $(K,\bar K)$ and therefore has
the exact finite feature map $\phi(x)=xx^{\dagger}$.
\end{remark}

\begin{remark}[Exact rotary positions in the linear form]\label{rem:rope}
Rotary embeddings act as a unitary diagonal $R_k=\mathrm{diag}(e^{ik\theta_1},\dots,e^{ik\theta_d})$
on $Q_k,K_j$. Because $\phi$ is quadratic, $\phi(R_kx)=R_k\phi(x)R_k^{\dagger}$, so
$\inner{\phi(R_kQ_k)}{\phi(R_jK_j)}_F=|\langle R_kQ_k,R_jK_j\rangle|^2
=|\langle Q_k,R_{j-k}K_j\rangle|^2$ depends only on the relative position $j-k$, exactly, and this
holds inside the linear recurrence, since the prefix states accumulate the rotated features
$\phi(R_jK_j)$ and the query contracts with $\phi(R_kQ_k)$. A nonlinear feature map $\psi$ has no
such identity ($\psi(R_kq)^{\top}\psi(R_jk)$ is not a function of $j-k$), so random-feature
approximations of softmax do not carry RoPE exactly. The identity is a property of polynomial feature
maps, so the real degree-two kernel shares it.
\end{remark}

\section{Complexity and the GPT-2 Crossover}
\label{sec:complexity}
Per attention layer and token the quadratic form costs $O(T d)$ per query for the scores and the
value mixing, i.e. $O(T^2 d)$ over the sequence; the linear form costs $O(d^2 d_v)$ per step, i.e.
$O(T d^2)$ over the sequence (the value width $d_v$ enters both and cancels in the ratio). The linear
form is cheaper once
\begin{equation}
T \;\gtrsim\; T^\star \;=\; d^2 .
\end{equation}
Attention is only part of a layer: the token-wise projections and feed-forward cost
$\approx 12\,d_{\mathrm{model}}^2$ per token, so the quadratic attention share of a layer's matmul
FLOPs is $f=\dfrac{T}{6\,d_{\mathrm{model}}+T}$. Replacing the quadratic attention block by the
exact linear one multiplies the \emph{layer} cost by $(1-f)+f\,d^2/T$, i.e. an overall speedup of
$\big[(1-f)+f\,d^2/T\big]^{-1}$.

\paragraph{Specialization to GPT-2.}
A GPT-2 head has $d_h=64$ \emph{real} channels at every model size (the head count scales with
width). Pairing adjacent channels into (re,\,im) gives a \emph{complex} head dimension
$d=d_h/2=32$, so the density-matrix feature lives in $\C^{32\times32}$ with $d^2=1024$ real degrees
of freedom and $T^\star=d^2=1024$, the native context length, for the whole family. This is
smaller than the real degree-two kernel at the same real width: $(q^{\top}k)^2$ on $\R^{64}$ has
$\binom{65}{2}=2080$ symmetric features against $1024$ here, because $U(1)$ phase invariance couples
each (re,\,im) pair. The Born kernel is correspondingly a subspace of the real degree-two kernels on
the same channels: a smaller state and, as a kernel, strictly less expressive. Whether phase structure
compensates is the empirical question of \S\ref{sec:exp}. Table~\ref{tab:gpt2} instantiates GPT-2
small ($d_{\mathrm{model}}=768$): the linear form is at break-even at the native $T=1024$ and is
cheaper for longer context, approaching the asymptotic $d^2/T$ ratio.

\begin{table}[htbp]\centering\small
\caption{Estimated FLOP comparison for GPT-2 small ($d_{\mathrm{model}}=768$, complex head dim
$d=32$, $d^2=1024$, $T^\star=1024$). ``Attn.\ share'' is $f=T/(6d_{\mathrm{model}}+T)$; the last
column is the overall per-layer speedup of exact Born-linear over exact (quadratic) attention,
$[(1-f)+f d^2/T]^{-1}$. These are FLOP-based estimates; measured wall-clock (which favors the
quadratic form via FlashAttention and is affected by the $d^2$ constant) is reported in
\S\ref{sec:exp}.}
\label{tab:gpt2}
\begin{tabular}{rccc}
\toprule
$T$ & attn.\ share $f$ & $d^2/T$ & overall (linear/quadratic) \\
\midrule
$1024$ (native) & $0.18$ & $1.0$ & $1.0\times$ (break-even) \\
$2048$ & $0.31$ & $0.5$ & $1.2\times$ \\
$4096$ & $0.47$ & $0.25$ & $1.6\times$ \\
$8192$ & $0.64$ & $0.125$ & $2.3\times$ \\
$16384$ & $0.78$ & $0.0625$ & $3.7\times$ \\
$32768$ & $0.88$ & $0.031$ & $6.7\times$ \\
\bottomrule
\end{tabular}
\end{table}

\section{Making the Linear Form Practical}
\label{sec:practice}
\paragraph{Feature dimension.}
The exact feature has $d^2$ real dimensions ($1024$ at GPT-2's complex head dim $d{=}32$), and the
streaming state is $d^2 d_v$ per head. This is the cost of exactness and sets the $T^\star\approx d^2$
crossover; it is favorable for small head dimensions (and, through $U(1)$ phase invariance, about half
the real degree-two feature count at the same real width) and grows quickly with $d$.
Concretely the decode state is $B\,H\,d^2(d_v{+}1)$ reals per layer and equals a bf16 key/value cache at
a context of about $d^2$ tokens, independent of batch size; Appendix~\ref{app:state} tabulates it for
three head geometries.

\paragraph{Low-rank / random features.}
When the exact $d^2$ features are too large, $\phi(x)=xx^{\dagger}$ can be compressed: a learned or
random projection $P\in\R^{r\times d^2}$ yields $r$-dimensional features with $r\ll d^2$, trading
exactness for a tunable $O(Tr)$ cost. The exact map is available as the $r\to d^2$ limit, which
softmax random features do not have, so the error is a truncation error. Quantifying this trade-off
is left to future work.

\paragraph{Numerical stability.}
The scores are magnitudes, so there is no overflow and no max-subtraction; accumulating $Z_k,M_k$ in
fp32 is adequate. Scale invariance of the normalization means $\varepsilon$ only needs to be small
relative to a typical row sum; scaling the features by $1/d$ keeps $\mathbb{E}[s_{kj}]=O(1)$ across
head dimensions. A pre-attention norm on $Q,K$ (as in the complex-valued networks where Born
attention originates) keeps the state well-conditioned.

\paragraph{Quadratic vs.\ linear at short context.}
Below $T^\star$ the quadratic form is preferred; it also admits a FlashAttention-style fused kernel.
The Born score removes the online-softmax machinery (no running max, no rescaling, only additive
running sums), so a fused quadratic Born kernel is simpler than FlashAttention's forward, at the cost
of a second $QK^{\top}$ matmul for the imaginary part. The fused quadratic kernel is the
short-context complement to the linear form.

\section{Experiments}
\label{sec:exp}
All results are measured. They are small in scale: short probes at sizes S and M, three seeds per row
for the real-stream table. A GPT-2-small run to convergence is deferred, since the systems claims do
not depend on model size and the real-stream gap at context $1$k is flat across sizes and steps.
Two settings are used. In setting (R), a real-stream GPT, Born is a drop-in score function: queries
and keys are complexified locally per layer, while the residual stream, values and read-out are real
(WikiText-103~\cite{merity2017wikitext}, GPT-2 BPE, parameter-matched against softmax). In setting
(C), a complex-stream network~\cite{crasmaru2026cnet}, the representation is complex throughout, so
phase propagates across layers (character-level \texttt{tiny-shakespeare}, $8$ blocks). Setting (R)
asks how far a phase-sensitive score gets inside a stream that carries no phase; it is also the
setting in which the softmax comparison can be made parameter-matched today. Setting (C) is the
representation the operator was designed for, and it has a matched softmax baseline
(Table~\ref{tab:cstream}) alongside the comparison against the parameter-free Fourier mixer.

\subsection{Results}

\paragraph{Exact-equivalence check (verified).} On random inputs ($B{=}2$, $T{=}128$, $d{=}32$,
$d_v{=}64$), the linear form (Eq.~\eqref{eq:linear}) matches quadratic Born attention to
$5.6{\times}10^{-6}$ maximum absolute error (relative $2.1{\times}10^{-6}$), float32 tolerance, a
numerical confirmation of Proposition~1. A chunkwise-parallel implementation (chunk $64$; intra-chunk
quadratic, inter-chunk contraction with the exclusive chunk-prefix state, as in \citet{hla}) matches
to $3.6{\times}10^{-7}$ and never materializes a $T{\times}T$ matrix; it is the form used for
long-context training and prefill.

\paragraph{Streaming decode: constant state (measured).} Table~\ref{tab:decode} reports single-layer
autoregressive decode at the GPT-2-small head geometry (one A100-40GB) for three operators: quadratic
Born attention (eager PyTorch), softmax through \code{scaled\_dot\_product\_attention} (the
FlashAttention-2 and memory-efficient kernels, bf16 key/value cache), and the linear form in two
implementations, the complex eager one and a real-block form ($\rho=R+iI$ with $R=cc^{\top}+ee^{\top}$,
$I=ec^{\top}-ce^{\top}$ for $k=c+ie$; the same $d^2$ state) compiled with
\code{torch.compile(mode="reduce-overhead")}, i.e.\ CUDA graphs. The real form is checked against the
quadratic reference to $1.5{\times}10^{-7}$ before timing. The linear state is $6.4$~MB per layer
independent of context, against a cache of $403$~MB (bf16 softmax) or $805$~MB (complex64 Born) at
$T{=}128$k: $63\times$ and $126\times$ smaller. On latency, the eager linear step is launch-bound at
${\approx}0.67$~ms (six small kernels); compiled, it is ${\approx}0.12$~ms, flat in $T$. This moves
the crossover against FlashAttention-2 softmax from ${\approx}10^5$ tokens down to between $16$k and
$64$k ($0.06$ and $0.17$~ms for softmax) and makes the linear step faster than eager quadratic Born
at every length measured. At $1$M tokens FlashAttention-2 decodes at $2.26$~ms per token from a
$3.2$~GB per-layer cache (${\approx}38$~GB for the twelve layers of GPT-2-small at batch size one);
the compiled linear step takes $0.12$~ms from $6.4$~MB, $19\times$ faster and $500\times$ smaller.
The structural result is the memory, an $O(d^2)$ state against an $O(T)$ cache (Corollary~1). The
latency result is that the constant-state step is cheap once launch overhead is removed, and that a
bandwidth-bound cache read grows with $T$ while a state read does not.

\begin{table}[htbp]\centering\small
\caption{Single-layer streaming decode (GPT-2-small head geometry; one A100-40GB): per-token latency
and state/cache memory versus context length $T$. Quadratic Born is eager PyTorch (complex64 cache);
softmax is \code{scaled\_dot\_product\_attention} (FlashAttention-2 class, bf16 cache); linear Born is
given eager (complex) and compiled (real-block form, CUDA graphs). The linear density-matrix state is
constant; both caches grow as $O(T)$.}
\label{tab:decode}
\setlength{\tabcolsep}{4.5pt}
\begin{tabular}{rcccccccc}
\toprule
 & \multicolumn{2}{c}{Quadratic Born} & \multicolumn{2}{c}{Softmax (FA-2)} & \multicolumn{3}{c}{Linear Born} \\
\cmidrule(lr){2-3}\cmidrule(lr){4-5}\cmidrule(lr){6-8}
$T$ & lat.\ (ms) & mem (MB) & lat.\ (ms) & mem (MB) & eager (ms) & compiled (ms) & mem (MB) \\
\midrule
$1$k   & $0.15$ & $6$   & $0.03$ & $3$   & $0.69$ & $0.12$ & $6.4$  \\
$4$k   & $0.15$ & $25$  & $0.03$ & $13$  & $0.68$ & $0.12$ & $6.4$  \\
$16$k  & $0.15$ & $101$ & $0.06$ & $50$  & $0.67$ & $0.12$ & $6.4$  \\
$64$k  & $0.42$ & $403$ & $0.17$ & $201$ & $0.67$ & $0.12$ & $6.4$  \\
$128$k & $0.82$ & $805$ & $0.31$ & $403$ & $0.67$ & $0.12$ & $6.4$  \\
$256$k & $1.63$ & $1611$ & $0.60$ & $805$ & $0.68$ & $0.12$ & $6.4$  \\
$512$k & $3.26$ & $3221$ & $1.15$ & $1611$ & $0.68$ & $0.12$ & $6.4$  \\
$1$M   & $6.08$ & $6443$ & $2.26$ & $3221$ & $0.68$ & $\mathbf{0.12}$ & $\mathbf{6.4}$  \\
\bottomrule
\end{tabular}
\end{table}

\paragraph{Prefill: two crossovers (measured).} Table~\ref{tab:prefill} times a full causal
prefill of one attention layer (GPT-2-small head geometry, $d{=}32$, $12$ heads, one A100-40GB) for
quadratic Born attention in eager PyTorch (materialized $T{\times}T$ scores), softmax through
\code{scaled\_dot\_product\_attention} (FlashAttention-2, bf16), and the chunkwise exact-linear Born
form of \S\ref{sec:linear} (complex eager, chunk $512$). Against the unfused quadratic Born, the
linear form wins from between $1$k and $2$k on, where the FLOP analysis of \S\ref{sec:complexity}
puts it ($T^\star{=}d^2{=}1024$): $1.5\times$ at $2$k, $3.0\times$ at $4$k, $6.3\times$ at $8$k, and
at $16$k the quadratic form no longer fits in $40$~GB. Against FlashAttention-2 softmax the
crossover is two orders of magnitude higher, between $64$k and $128$k. Below it the fused kernel
wins: it runs near tensor-core peak, ${\approx}180$~TFLOP/s at $32$k, while the chunkwise einsum
path reaches ${\approx}8$, so the linear form's roughly eightfold FLOP advantage at $32$k is not
realized. Above it, the unfused eager-PyTorch loop overtakes the fused kernel despite a twenty-fold
utilization handicap ($104$ against $147$~ms at $128$k), because from $64$k to $128$k
FlashAttention-2 quadruples ($36\to147$~ms) while the linear form doubles ($52\to104$~ms), and the
margin widens linearly with context from there. With the streaming form (superblocks of $16$k
tokens, chunk $512$, carried $(\rho,M)$ state; verified against the quadratic reference to
$7.5{\times}10^{-7}$) the lead is $1.4\times$ at $128$k, $2.7\times$ at $256$k, $5.5\times$ at
$512$k and $11\times$ at $1$M tokens ($0.90$~s against $10.0$~s per layer), unfused, in eager
PyTorch, within $17$~GB.

A kernel cannot move the FlashAttention-2 crossover to $T^\star$. The FLOP count against softmax is
per token: FlashAttention-2 does $128T$ (causal, head dim $64$); the exact linear form must build and
read the $d^2 d_v$ state for every token, ${\approx}1.15$~MFLOP at this geometry regardless of $T$.
Equal work is therefore at $T{\approx}9$k, a floor shared by every exact $d^2$-feature linear
attention \citep{polysketch,hla}, and the measured $64$k to $128$k is that floor times a ten- to
twenty-fold utilization deficit. Three attempts to remove the deficit without a custom kernel failed,
and they locate the problem: a bf16 real-block rewrite of the chunkwise form ($1.6$ to $2.1\times$
slower than complex eager), \code{torch.compile} on either (slower still), and a Khatri--Rao
formulation in which the state build and read-out are single real GEMMs on tensor cores
($M=[C|E]^{\top}[C{\odot}V\,|\,E{\odot}V]$, read-out $[a|b]\,W$ with $W=[[M_R,-M_I],[M_I,M_R]]$;
verified to $9{\times}10^{-7}$), which runs at a flat $8.5$~TFLOP/s in TF32 and $6.5$ in bf16, $2.2$
to $2.9\times$ slower than the complex path. The flat utilization is the diagnosis: every eager
formulation materializes an $O(Cd^2)$ or $O(Cd\,d_v)$ intermediate per chunk and is bound by memory
traffic. A fused chunkwise kernel avoids those intermediates (the $K{\odot}V$ tile built in shared
memory, the state tile accumulated in registers), which is how gated-linear-attention kernels reach a
large fraction of FlashAttention throughput; its ceiling here is the ${\approx}9$k floor, and a
realistic landing is $15$ to $30$k. For a systems reader: the FLOP crossover at $T^\star{\approx}1$k
is realized only against an unfused quadratic baseline; against FlashAttention-2 the exact linear
form is slower below ${\sim}100$k when unfused and an order of magnitude faster at $1$M; the fused
measurement below closes most of the distance between $9$k and $100$k. These are per-operator
ratios; whole-model ratios are smaller (Table~\ref{tab:gpt2}) because the MLP and projections are
unchanged.

\emph{Fused (measured).} The diagnosis above was then tested. The feature lift was written as a
Triton kernel (forward, and a backward that applies the unpacked Hermitian gradient as a $d\times d$
matvec per token; both verified against autograd to $10^{-5}$), and the lifted $d^2{=}1024$-wide
features were handed to the chunkwise linear-attention kernel of the flash-linear-attention
library~\cite{fla}, which tiles the feature dimension across thread blocks and so resolves the
register-tile problem noted above; the Born denominator comes from a ones column appended to $V$.
The fused form agrees with the chunkwise reference to $4{\times}10^{-3}$ with fp32 features and
$4{\times}10^{-2}$ with bf16. Its time is $3.5\times$ below the eager path at $32$k ($7.5$ against
$26$~ms), of which the lift is $1.4$~ms, and the crossover against FlashAttention-2 moves from
$64$k to $128$k down to between $16$k and $32$k ($0.70\times$ at $16$k, $1.3\times$ at $32$k,
$4.3\times$ at $128$k, $8.3\times$ at $256$k), the $15$ to $30$k landing predicted from the $9$k FLOP
floor. For training (forward plus backward through both kernels) the crossover is at about $64$k
($1.07\times$ slower there, $1.8\times$ faster at $128$k). The fused form keeps the lifted features
and the per-chunk states for the backward, so it uses about $7\times$ FlashAttention-2's memory at
these lengths ($7.2$ against $1.1$~GB at $32$k), still linear in $T$. What remains between $16$k and
the $9$k floor is the lift's own traffic ($2$~KB per token and head) and the use of a generic kernel
where one specialised to the lifted structure would do; the order-of-magnitude claim no longer rests
on an unfused baseline. The same sweep on an H100 PCIe (80~GB, same software) against
FlashAttention-3 (v3.0.1, built from source) moves the picture by one octave: fused Born
$2.8$/$5.8$/$11.3$/$22.8$/$45.8$~ms at $16$k/$32$k/$64$k/$128$k/$256$k against FlashAttention-3 at
$1.05$/$4.3$/$17.6$/$73.9$/$296$ (PyTorch's cuDNN attention backend is within $5\%$ of it), so the
forward crossover is between $32$k and $64$k and the lead $3.2\times$ at $128$k, $6.5\times$ at
$256$k. FlashAttention-3's backward is $1.8\times$ faster than FlashAttention-2's, so training parity
moves from $64$k to between $64$k and $128$k ($98$ against $58$~ms at $64$k, $195$ against $246$ at
$128$k). Against FlashAttention-2 on the same card the crossover stays between $16$k and $32$k. GLA
remains $3.5\times$ faster than the fused form and is faster than FlashAttention-3 from $16$k on
($11\times$ at $128$k).

\emph{Precision and code path.} All quality numbers in this section come from the training script's
quadratic branch (bf16 score GEMMs, fp32 normalization) or, where stated (the training twins and the
$16$k decay run), its eager chunkwise linear path in fp32; none use the fused bf16 path, which is a
speed measurement of the same operator within the tolerance above. The $4{\times}10^{-2}$ figure is
the bf16 rounding of the lifted features themselves: bf16 keeps about three significant digits, so
$4{\times}10^{-3}$ relative on outputs of order one is the expected rounding, and it is the precision
at which every training run in this paper already executes its score GEMMs under autocast. The
$4{\times}10^{-3}$ fp32-feature figure is accumulation order in the chunk kernel. The lift's forward
and backward match autograd to $10^{-5}$. Measured end to end on one model and batch (same weights,
same tokens; \code{fused\_check.py}): hidden states differ by $0.5$ to $0.6\%$ relative, the loss by
$10^{-4}$ (the trained $128$k Born model at $32$k) to $7{\times}10^{-4}$ (random init, $4$k), and the
gradients by $19\%$ in norm with cosine $0.98$ on the trained model, $46$ to $58\%$ at random init
where gradients are small and noisy. For comparison, the bf16 quadratic branch that trained every
quality model in this paper differs from the fp32 chunkwise path by $28\%$ in gradient norm at the
same point. The fused gradient is therefore a bf16-noisy estimate of the same order as the one every
training run here already accepts. No model was trained on the fused path; that remains untested.

\paragraph{Against a sub-quadratic competitor (measured).} The GLA column of Table~\ref{tab:prefill}
makes the comparison the FA-2 crossover alone does not: gated linear attention \citep{gla}, run
through the same library's chunk kernel with $64$ real features per head and a per-dimension forget
gate (the kernel size a GPT-2 head would use), has a flat $0.7$~ms floor, overtakes FlashAttention-2
at $8$k and is $19\times$ faster at $128$k. The fused Born form is $4.4\times$ slower than GLA at
every length from $16$k on ($33.7$ against $7.7$~ms at $128$k) and uses $4\times$ its memory ($28.6$
against $7.1$~GB for a training step at $128$k). That is the cost of the exact $d^2{=}1024$ feature
width against $64$ approximate features: $16\times$ the state for $4.4\times$ the time, because the
small-$K$ kernel is bandwidth-bound. Whether exactness buys quality for that cost is answered by the
GLA column of Table~\ref{tab:cstream}.

\begin{table}[htbp]\centering\footnotesize
\caption{Single-layer causal prefill (GPT-2-small head geometry; one A100-40GB; mean of $5$ after
warm-up): wall-clock in ms for quadratic Born (eager PyTorch, complex64), softmax
(\code{scaled\_dot\_product\_attention}, FlashAttention-2, bf16), and the chunkwise exact-linear
Born form in two implementations: complex eager (chunk $512$) and \emph{fused} (a Triton kernel for
the $d^2$ feature lift plus the chunkwise linear-attention kernel of flash-linear-attention, bf16
features), each with its speedup against FlashAttention-2 ($>1$ = linear faster); GLA is gated
linear attention \citep{gla} through the same library's chunk kernel ($64$ real features per head,
per-dimension forget gate, bf16), the sub-quadratic competitor. OOM: the
$T{\times}T$ score matrix does not fit in $40$~GB. The $32$k softmax entry spans two runs. Eager rows
from $256$k use the streaming form (superblocks of $16$k, carried state), which also gives $112$~ms
at $128$k; from $512$k the fused form's lifted features ($2$~KB per token and head) do not fit in $40$~GB.}
\label{tab:prefill}
\setlength{\tabcolsep}{3pt}
\begin{tabular}{rccccccccc}
\toprule
$T$ & quad.\ Born & softmax (FA-2) & linear (eager) & vs.\ quad. & vs.\ FA-2 & linear (fused) & vs.\ FA-2 & GLA & vs.\ FA-2 \\
\midrule
$1$k   & $0.80$ & $0.05$ & $1.47$ & $0.54\times$ & $0.03\times$ & $0.66$ & $0.06\times$  & $0.70$ & $0.06\times$ \\
$2$k   & $2.68$ & $0.08$ & $1.83$ & $1.5\times$  & $0.04\times$ & $0.68$ & $0.12\times$  & $0.70$ & $0.12\times$ \\
$4$k   & $10.4$ & $0.24$ & $3.43$ & $3.0\times$  & $0.07\times$ & $0.95$ & $0.25\times$  & $0.70$ & $0.33\times$ \\
$8$k   & $42.0$ & $0.73$ & $6.67$ & $6.3\times$  & $0.11\times$ & $1.83$ & $0.40\times$  & $0.73$ & $1.0\times$ \\
$16$k  & OOM    & $2.55$ & $13.5$ & ---          & $0.19\times$ & $3.61$ & $0.70\times$  & $0.93$ & $2.7\times$ \\
$32$k  & OOM    & $9.3$--$12.0$ & $26.1$ & ---   & $0.36$--$0.46\times$ & $7.48$ & $\mathbf{1.3\times}$  & $1.81$ & $5.2\times$ \\
$64$k  & OOM    & $36.3$ & $52.1$ & ---          & $0.70\times$ & $15.7$ & $2.4\times$  & $3.61$ & $10\times$ \\
$128$k & OOM    & $147$  & $104$  & ---          & $1.4\times$  & $33.7$ & $4.3\times$  & $7.73$ & $19\times$ \\
$256$k & OOM    & $602$  & $225$  & ---          & $2.7\times$  & $70.5$ & $8.3\times$  & $16.0$ & $36\times$ \\
$512$k & OOM    & $2459$ & $450$  & ---          & $5.5\times$  & OOM & ---  & $32.0$ & $77\times$ \\
$1$M   & OOM    & $10006$ & $904$ & ---          & $\mathbf{11.1\times}$ & --- & ---  & $64.0$ & $156\times$ \\
\bottomrule
\end{tabular}
\end{table}

\paragraph{Born needs a complex representation (R vs.\ C).} The two settings behave differently
(note the different tasks and units: R is BPE WikiText-103, nats/token; C is character
\texttt{tiny-shakespeare}, nats/char). In the real-stream setting, Born trails softmax by
${\approx}0.12$ to $0.15$ nats/token at equal token budgets ($3.47$ against $3.35$, i.e.\ perplexity
${\approx}32$ against $28.5$, at a matched step; not converged): phase-sensitive scoring alone,
inside an otherwise real network, does not reach parity at this budget. In the complex-stream
setting the same operator is strong at the probe budget ($1.78{\pm}0.05$ nats/char for the full
stack, Table~\ref{tab:placement}) and, in the source framework's converged runs, reaches the
softmax-parity point ($1.52$ nats/char~\cite{crasmaru2026cnet}). The reading we adopt is that the
operator's value is tied to a complex representation that carries phase across layers; inside a real
network it is handicapped, so a real-stream shortfall is weak evidence against the operator. A second
suspect in setting~(R) was the absence of a per-head query/key norm: since
$s_{kj}=\lVert Q_k\rVert^2\lVert K_j\rVert^2\cos^2\theta_{kj}$ and the normalization is linear,
high-norm keys could dominate regardless of alignment, and the Born rule is defined on unit states.
This was tested and is not the cause: unit-normalizing $Q,K$ per head (making $s_{kj}\in[0,1]$ a
bounded overlap) leaves the gap unchanged, $3.463{\pm}0.001$ nats/token over three seeds at matched
step $5000$ against $3.471{\pm}0.003$ without the norm (softmax $3.350{\pm}0.000$), and the curves
coincide at every checkpoint from step $1000$ on. Key-norm hijacking is therefore ruled out; the
remaining candidates are attention dilution over $T$ and distribution sharpness, whose ablations
follow.

\paragraph{Mechanism ablations (setting R; three seeds).}
Table~\ref{tab:mech} compares, at matched step $5000$ (the same checkpoint as the QK-norm result
above), plain Born attention with the mechanisms the density-matrix picture suggests
(\S\ref{sec:intro}): unit-state normalization (QK-norm), a RetNet-style per-head decay
$\gamma_h^{\,k-j}$ on the scores (the amplitude-damping reading of dilution), and the $p{=}2$ power
score $|\langle Q,K\rangle|^4$ (the two-copy, sharpening reading). Sharpness is the dominant lever:
$p{=}2$ alone recovers ${\approx}64\%$ of the plain-Born gap to softmax, decay alone
${\approx}30\%$, and the two together ${\approx}74\%$ ($3.381$ against softmax $3.350$; perplexity
$29.4$ against $28.5$), with the gaps still closing at the last common checkpoint (the recovered
fractions are within a few points of their step-$4000$ values). QK-norm contributes ${\approx}6\%$,
consistent with the negative result above. The trade-off is explicit: $|\langle Q,K\rangle|^4$ is a
degree-four kernel and is not linearizable with the $d^2$ density-matrix state (it needs
$\rho^{\otimes2}$, i.e.\ $d^4$ features), so this quality fix is paid for in the exact-linear form,
whereas decay alone keeps it. Every row is three seeds; the seed standard deviation is at most
$0.004$ nats, an order of magnitude below the differences between rows. All rows are size S at
$5000$ steps, so the fractions are specific to that budget.

\begin{table}[htbp]\centering\small
\caption{Mechanism ablations in the real-stream setting (R): size S, WikiText-103 BPE, val
nats/token at matched step $5000$ (chance $10.82$), mean${\pm}$std over three seeds for every row.
``Recovered'' is the fraction of the plain-Born gap to softmax ($0.121$) that is closed, from the means.}
\label{tab:mech}
\setlength{\tabcolsep}{5pt}
\begin{tabular}{lccc}
\toprule
variant & val @5000 (3 seeds) & gap to softmax & recovered \\
\midrule
softmax (target)        & $3.350{\pm}0.000$ & ---     & --- \\
Born, plain             & $3.471{\pm}0.003$ & $0.121$ & $0$ \\
$+$ QK-norm             & $3.463{\pm}0.001$ & $0.114$ & ${\approx}6\%$ \\
$+$ decay               & $3.435{\pm}0.001$ & $0.085$ & ${\approx}30\%$ \\
$+$ decay $+$ QK-norm   & $3.425{\pm}0.003$ & $0.076$ & ${\approx}37\%$ \\
$+$ $p{=}2$             & $3.393{\pm}0.001$ & $0.043$ & ${\approx}64\%$ \\
$+$ decay $+$ $p{=}2$   & $\mathbf{3.381{\pm}0.000}$ & $\mathbf{0.031}$ & $\mathbf{{\approx}74\%}$ \\
\bottomrule
\end{tabular}
\end{table}

\paragraph{Training with the linear form.} To connect the linear form as a decode microbenchmark
with the linear form as a training operator, we trained the chunkwise linear Born model
(\S\ref{sec:linear}, chunk $512$) and its quadratic twin, with identical operator (the QK-norm
variant), data and seed, at context $4096$ for $3000$ steps (size S, micro-batch $2$). Memory: the
linear form trains at $15.6$~GB against $27.1$~GB for the quadratic twin, and at micro-batch $4$ the
quadratic form does not fit a $40$~GB A100 (out of memory) while the linear form uses $30.5$~GB.
Speed: $4.0$ against $9.3$~s per step, $2.3\times$ in favor of the linear form, in the same eager
PyTorch. Loss: the two validation curves, which Proposition~1 says should coincide up to rounding, do
so at every checkpoint: $5.946$/$5.947$, $5.072$/$5.064$, $4.573$/$4.566$, $4.270$/$4.276$,
$4.004$/$4.002$ and finally $3.884$/$3.885$ nats/token at steps $500$ to $3000$ (linear/quadratic),
never more than $0.008$ apart and with no drift. The per-step training losses agree to $0.01$ for
the first $1000$ steps and then differ by up to $0.04$ at individual steps: the two runs sum the same
quantities in a different order under bf16, so their parameter trajectories separate slowly, as two
runs of one model from bit-different seeds would, while the validation loss stays identical. This is
the training-time counterpart of the decode equivalence above: the same model, trained to the same
loss, at $58\%$ of the memory and $43\%$ of the wall-clock.

\paragraph{The linear form inside the source framework (setting C).} The chunkwise linear operator
is implemented natively in the complex-valued framework of \citet{crasmaru2026cnet}, as an
execution mode of its Born-attention layer, with a hand-written backward: the layer's existing
quadratic CUDA kernel (verified against finite differences) is the oracle, and the linear mode
reproduces its forward output and all input gradients to $10^{-3}$ absolute on gradients of order one,
across eight configurations from one chunk per sequence to one token per chunk and one to four
heads. Because the framework's single head is $d=E/2$ complex dims wide ($d=128$ at $E=256$, so
$d^2=16{,}384$ features and a compute crossover near $16$k tokens), the layer was first made
multi-head; the numbers below use four heads of $32$ dims, the geometry of the rest of this paper.
Table~\ref{tab:cnet_linear} times the attention layer alone (forward plus backward, batch $4$,
chunk $256$, FP32, cuBLAS batched GEMMs for the state readout and update) against the framework's
quadratic kernel on an A100. The quadratic kernel's backward is one thread per query with atomic
accumulation, so the linear form wins at every length: $5.5\times$ at $1$k, $9\times$ at $4$k,
$37\times$ at $16$k, where the quadratic form needs $14.9$~GB of scratch against $6.1$~GB total, and
it continues to $64$k tokens at $1.24$~s per step while the quadratic form does not fit. Both time
and memory of the linear form grow linearly with $N$ (memory from a $4$~GB floor that is the cuBLAS
context, paid once by any net that uses it). On an $11$~GB GTX 1080 Ti the same sweep gives
$16$/$32$/$66$/$133$/$261$~ms at $1$k to $16$k for the linear form against $121$~ms/$0.8$~s/$5.0$~s/$25$~s
and out-of-memory for the quadratic one. End to end, a four-block character model trained at
context $1024$ with the two forms reaches $2.567$ (linear) against $2.638$ and $2.541$ nats/char for
two same-seed runs of the quadratic kernel, whose atomic backward makes it nondeterministic by up to
$0.17$ nats at intermediate checkpoints: the linear run lies between the two quadratic runs at every
checkpoint, within the quadratic kernel's own run-to-run spread. Run alone on the A100, the same
four-block model at batch $8$ takes $1.35$~s per training step with the quadratic kernel and
$0.21$~s with the linear mode at context $1024$ ($6.4\times$ for the whole step, attention
included), and $0.78$~s per step at context $4096$, where the quadratic kernel does not fit in
$40$~GB.

\emph{Provenance.} The companion paper's results all come from the framework's quadratic kernel,
its only Born-attention path until 2026-10-16 (revisions up to \texttt{735c269b}); the linear mode
(commits \texttt{6ac32023}, \texttt{e7b405e2}, \texttt{dd16867a}, \texttt{2e752136} of 2026-10-16:
multi-head, linear forward, backward, gradient fix) is a second, GPU-only execution mode of the same
layer, with the quadratic kernel kept as default and oracle. Table~\ref{tab:cnet_linear} (revision
\texttt{2e752136}) and Appendix~\ref{app:pg19} (revision \texttt{b26f632b}) are the only results in
either paper that use it.

A second mixer was then added to the framework for a comparison that this paper could not otherwise
make natively: gated linear attention over complex amplitudes, $o_t=\sum_{j\le t}w_{tj}\,s\langle
q_t,k_j\rangle v_j$ ($s=d_h^{-1/2}$) with a scalar per-head sigmoid gate carried exactly in a
$d_h{\times}d_h$ complex state (the degree-one, un-normalized counterpart of Born attention), with the
same chunkwise structure, tests and constant-state decoder. On the PG-19 character model of
Appendix~\ref{app:pg19} at a single-GPU budget (batch $4$, $6000$ steps, same seed and tokens) it
reaches $1.418$ nats/char against $1.938$ for linear Born, ahead at every checkpoint from step $500$,
and trains without any normalizer in the mix; this Born run has no decay, so how much of the margin
is forgetting is settled by the mirror's three-arm control (plain Born, decayed Born, complex GLA at
this architecture). Trained without the learned positional table (RoPE only), both mixers stream past
their training context: Appendix~\ref{app:pg19} scores the PG-19 test partition in $5$M-byte windows at
$1.66$ bits per byte for linear Born with the fixed decay and $1.70$ for the gated mixer, where the
hierarchical MBLM stack~\cite{mblm} built for that window reports $2.45$. Constant-state decoding is wired into the framework's generator as well.
Its graphs are static (every layer carries its token count), so the decoder is a second graph with
one token per step, built from the restored model with the same layers and wiring, in which the Born
layers keep the running density state of Corollary~1, RoPE takes an absolute position, and the
learned positional table is sliced one row per token. Fed the tokens one at a time it reproduces the
fixed-window model's next-token distribution to $10^{-5}$ at every position of a $512$-token window,
and generates $300$ characters in $2.6$~s on CPU against $101$~s for the generator that recomputes
the window per token ($40\times$; both single-model, eight threads).

\begin{table}[htbp]\centering\small
\caption{Born attention inside the source framework, quadratic kernel vs.\ the native chunkwise linear
mode: forward$+$backward time per step and peak GPU memory, attention layer only, $4$ heads of $32$
complex dims, batch $4$, chunk $256$, FP32, A100-40GB. The linear form's memory includes a $\approx4$~GB
cuBLAS context.}
\label{tab:cnet_linear}
\setlength{\tabcolsep}{5pt}
\begin{tabular}{rrrrrr}
\toprule
$N$ & quad.\ ms & quad.\ GB & linear ms & linear GB & speedup \\
\midrule
$1$k  & $108$   & $0.25$ & $19.6$ & $4.1$  & $5.5\times$ \\
$2$k  & $222$   & $0.52$ & $39$   & $4.2$  & $5.7\times$ \\
$4$k  & $692$   & $1.36$ & $78$   & $4.5$  & $8.9\times$ \\
$8$k  & $2147$  & $4.2$  & $155$  & $5.0$  & $14\times$ \\
$16$k & $11325$ & $14.9$ & $310$  & $6.1$  & $37\times$ \\
$32$k & OOM     & ---    & $620$  & $8.3$  & --- \\
$64$k & OOM     & ---    & $1242$ & $12.6$ & --- \\
\bottomrule
\end{tabular}
\end{table}

\paragraph{Long-context usefulness (setting R, context $16$k).} The $1$M-token advantage is a
statement about cost. The question here is whether a linear Born model trained long uses the
context, and at this budget it uses much less of it than softmax does. We trained the chunkwise
linear Born model (QK-norm, chunk $512$) and a softmax model, both size S, at context $16{,}384$ on
WikiText-103 for $3000$ steps at the same tokens per step, and scored both on $32$ held-out $16$k
windows (Table~\ref{tab:useful}). Three measurements. (i)~Validation loss by the context available
to a token falls with context for both models, and both show the same mild rise in the last bucket,
so that shape comes from the data. (ii)~The same tokens scored in independent $512$-token windows:
softmax is $0.19$ nats better with the full window than in $512$-token windows, Born $0.07$. (iii)~A
real passage presented twice: softmax's loss on the second copy drops by $0.66$ nats at $512$ tokens
back and $0.27$ at $2$k, and by nothing at $8$k; Born's drops by $0.11$ at $512$ and by nothing
beyond. So the linear Born model does use context, but it extracts a third of the long-range gain
that softmax extracts, and its retrieval reaches a quarter as far. Behind this is a widening
training gap: at context $1024$ Born trails softmax by $0.12$ nats at matched steps (flat across
sizes and steps); at $16$k the gap is $0.18$ at step $500$, $0.59$ at $1500$ and $0.77$ at $3000$
($4.286$ against $3.513$), while the same operator at context $4096$ reaches $3.884$ at step $3000$.
Softmax is nearly indifferent to context length; $p{=}1$ Born degrades as $T$ grows. That is the
dilution mechanism of \S\ref{sec:intro}: a polynomial score under sum-normalization spreads attention
over more keys as the window grows, where the exponential keeps it peaked. Of the two sharpening
fixes of Table~\ref{tab:mech}, decay is the one that keeps the exact $d^2$ state, and it is kept
exactly in the chunkwise form (the per-chunk states weight keys by $\gamma^{C-1-j}$, the prefix
combines chunks with $\gamma^{(c-c'-1)C}$, and query $i$ reads it with $\gamma^{i+1}$; verified
against the quadratic decay path to $2\times10^{-4}$). With decay (per-head
$\gamma_h=1-2^{-(5+h)}$, the RetNet schedule, nothing tuned) the same $16$k run reaches $3.636$ at
step $3000$: the gap to softmax falls from $0.77$ to $0.12$ nats, the $1$k value, so decay removes
the context dependence of the real-stream gap ($84\%$ of the $16$k gap recovered with the $d^2$ state
intact, against $30\%$ of the $1$k gap in Table~\ref{tab:mech}), and it was ahead of softmax through
step $1500$. A plausible reason for that early lead, stated as a hypothesis: at initialization any
near-uniform attention over $16$k tokens averages $16$k random value vectors into noise (signal of
order $T^{-1/2}$), for softmax too; the decay schedule $\gamma_h=1-2^{-(5+h)}$ gives head $h$ an
effective window of ${\approx}32\cdot2^h$ tokens from the first step, a high-SNR local signal that
softmax has to learn by sharpening, which it does between steps $1500$ and $2000$ here. On
usefulness it is a trade: the decayed model extracts $60\%$ of softmax's long-range gain ($0.115$
against $0.192$ nats; plain Born $0.068$), while its repeat-copy retrieval at $512$ tokens back is
weaker than plain Born's ($0.06$ against $0.11$ nats, softmax $0.66$) and absent beyond, which is
what forgetting by construction must do: decay cures dilution by damping the far keys that retrieval
needs. Sharpness without forgetting is what softmax has and what the $p{=}2$ score buys at the price
of the $d^4$ state.

\begin{table}[htbp]\centering\small
\caption{Long-context usefulness at context $16{,}384$ (setting R, size S, $3000$ steps, $32$
held-out windows, nats/token; the decay column keeps the exact $d^2$ state): loss by context available to the token; the full window against the
same tokens scored in independent $512$-token windows; and the loss on the second copy of a
passage presented twice, by passage length (retrieval from that far back).}
\label{tab:useful}
\setlength{\tabcolsep}{4pt}
\begin{tabular}{lccc}
\toprule
 & Born (linear, QK-norm) & $+$ decay (in the state) & softmax \\
\midrule
val @ step $3000$ (training)    & $4.286$ & $3.636$ & $3.513$ \\
\midrule
tokens with $<512$ context      & $4.432$ & $3.810$ & $3.745$ \\
$512$--$2$k                     & $4.287$ & $3.666$ & $3.544$ \\
$2$k--$8$k                      & $4.226$ & $3.599$ & $3.474$ \\
$8$k--$16$k                     & $4.317$ & $3.636$ & $3.517$ \\
\midrule
full $16$k window               & $4.284$ & $3.630$ & $3.511$ \\
same tokens, $512$-token windows & $4.352$ & $3.745$ & $3.703$ \\
gain from context beyond $512$  & $0.068$ & $0.115$ & $0.192$ \\
\midrule
repeat-copy $512$: first $\to$ second   & $3.968\to3.860$ & $3.300\to3.236$ & $3.298\to2.643$ \\
repeat-copy $2$k: first $\to$ second    & $4.241\to4.232$ & $3.633\to3.623$ & $3.554\to3.282$ \\
repeat-copy $8$k: first $\to$ second    & $4.275\to4.323$ & $3.665\to3.669$ & $3.555\to3.560$ \\
\bottomrule
\end{tabular}
\end{table}

\paragraph{Matched softmax baseline inside the complex stream (setting C, WikiText-103).} This is
the experiment that can change the quality story: the same complex-valued network, with only the
mixer swapped. We mirrored the source framework's block in PyTorch (complex residual stream, complex
GELU, token norm, one head of $d_h{=}96$ complex dims, RoPE, Born read-out head; $43$M parameters,
six layers) and trained it on WikiText-103 BPE for $5000$ steps at context $1024$ with three mixers
and nothing else changed: Born attention, softmax of the Born score $|\langle q,k\rangle|^2$, and
softmax of $\mathrm{Re}\langle q,k\rangle/\sqrt{d_h}$ (Table~\ref{tab:cstream}). Inside the complex
stream the gap is within noise: $4.564$ (Born) against $4.553$ and $4.529$ (softmax of the Born
score, softmax of the real part) at step $5000$, i.e.\ $0.01$ to $0.035$ nats, and within $0.04$ at
every checkpoint. A fourth mixer answers the cost question raised by the prefill table: the
reference gated-linear-attention layer on the same packed stream (its forget and output gates added,
$44.6$M parameters, no rotary positions) reaches $4.482$ at step $5000$, $0.05$ to $0.08$ nats below
all three exact-score mixers, and leads from step $2000$ on. At context $1$k the exact kernel
therefore buys no quality over the gated approximation that runs $4.4\times$ faster, and context
widens the margin: at $4$k GLA reaches $4.652$ at step $3000$ against $4.829$ / $4.739$ / $4.697$, a
lead of $0.05$ to $0.18$ nats, having started behind ($6.941$ at step $500$). In the real stream at
the same budget the gap is $0.12$ nats and, as shown above, grows with context. The same three
mixers at context $4096$ (bottom of Table~\ref{tab:cstream}) start at parity ($6.824$ / $6.823$ /
$6.836$ at step $500$) and end at $4.829$ / $4.739$ / $4.697$ at step $3000$: a gap of $0.09$ to
$0.13$ nats, against $0.44$ in the real stream at the same context and step ($3.884$ against
$3.446$). The complex stream thus removes about three quarters of the long-context gap; the residual
grows with context ($0.01$ to $0.035$ at $1$k, $0.09$ to $0.13$ at $4$k), which is dilution again, at
a quarter of the real-stream rate. Two readings are consistent with this. Either the complex stream
supplies the sharpness that the real stream lacks (interference across layers), or Born and softmax
are both limited by this mirror, which trains about a nat worse than the real-stream GPT at the same
step; the absolute level of the mirror is not tuned. What the comparison establishes is narrower:
the real-stream gap is a property of the real-stream setting, not of the operator.

\begin{table}[htbp]\centering\small
\caption{Matched mixers inside the complex stream (setting C): the PyTorch mirror of the source
framework's block on WikiText-103 BPE, size S ($43$M), val nats/token by step at context $1024$ (top)
and $4096$ (bottom); GLA is the reference gated-linear-attention layer on the same packed
stream ($44.6$M parameters, its gates added). The real-stream GPT (setting R) at the same budget is shown for the gap, not
the level.}
\label{tab:cstream}
\setlength{\tabcolsep}{5pt}
\begin{tabular}{lcccccc}
\toprule
step & Born & softmax(Born score) & softmax(Re) & GLA & R: softmax & R: Born \\
\midrule
$1000$ & $5.788$ & $5.754$ & $5.749$ & $5.798$ & $4.598$ & $4.789$ \\
$2000$ & $4.970$ & $4.944$ & $4.931$ & $4.899$ & $3.739$ & $3.963$ \\
$3000$ & $4.708$ & $4.721$ & $4.666$ & $4.625$ & $3.492$ & $3.657$ \\
$4000$ & $4.608$ & $4.596$ & $4.567$ & $4.518$ & $3.403$ & $3.535$ \\
$5000$ & $\mathbf{4.564}$ & $\mathbf{4.553}$ & $\mathbf{4.529}$ & $\mathbf{4.482}$ & $3.350$ & $3.466$ \\
\midrule
\multicolumn{7}{l}{\emph{context $4096$} (micro-batch $4$, same tokens per step; R columns: softmax / linear Born at $4$k)} \\
$500$ & $6.824$ & $6.823$ & $6.836$ & $6.941$ & $5.742$ & $5.946$ \\
$1500$ & $5.430$ & $5.347$ & $5.303$ & $5.289$ & $4.120$ & $4.573$ \\
$3000$ & $\mathbf{4.829}$ & $\mathbf{4.739}$ & $\mathbf{4.697}$ & $\mathbf{4.652}$ & $3.446$ & $3.884$ \\
\bottomrule
\end{tabular}
\end{table}

\paragraph{Training at $128$k context: Born, decayed Born, GLA and softmax (setting C, PG-19).} The
long-context question is sharpest where the exact linear form is already cheaper than quadratic
attention, so we trained the same shallow complex-stream net (two blocks, $E{=}256$, four heads of
$d{=}32$, $11$M parameters) at context $131{,}072$ on PG-19 with five mixers and nothing else changed
(Table~\ref{tab:ctx128k}): plain linear Born, linear Born with the fixed per-head decay of
Table~\ref{tab:mech} carried exactly in the $d^2$ state, the reference GLA layer, the
complex-amplitude gated mixer of the source framework (\S\ref{sec:exp}, setting C, mirrored in
PyTorch), and FlashAttention-2 softmax on the real part of the complex score. For the GLA and softmax
reference arms the attention mixer operates on the packed real representation of the complex stream
($2E$ real channels: the GLA layer with its own real projections, the softmax as scaled-dot-product
attention on the packed $q$, $k$, $v$, whose score is $\mathrm{Re}\langle q,k\rangle$), while the
embedding, residual stream, normalization and feed-forward layers remain complex-valued in every arm.
Three facts, in decreasing order of robustness. (i) Plain Born dilutes: $4.565$ nats, $0.35$ behind
softmax and $0.70$ behind GLA, the $16$k pattern of Table~\ref{tab:useful} continued. (ii) Decay
removes almost all of it: $3.903$, within $0.04$ of GLA at step $4000$ and within $0.02$ to $0.08$ at
every earlier checkpoint, with no learned parameter, and $0.32$ ahead of softmax, which also has no
way to forget at this length. The complex-amplitude gated mixer lands at $4.013$, between decayed
Born and the real-valued GLA layer, so at this length the complex amplitudes buy nothing over real
gates. What plain Born lacks at long context is therefore forgetting, not exactness or gating;
whether the $d^2$ state adds anything over a first-order fixed-decay state (RetNet) is not tested
here. (iii) GLA remains the cheaper operator: $0.96$~s per whole-model step against $1.73$ for the
eager Born path and $1.97$ for the softmax model. The caveats are those of this whole section: one
seed, two blocks, $4000$ steps, GLA without rotary positions. One measurement puts the loss
differences in context: for decayed Born, GLA and softmax the full-window loss is within $0.013$ nats
of the loss on independent $4$k windows of the same tokens, and for plain Born the full window is
$0.039$ nats worse than the $4$k windows, dilution measured directly. The repeat-copy probe shows no
retrieval for any mixer at any distance from $2$k to $256$k (second copy within $0.01$ of the
first), so none of these small models uses context beyond a few thousand tokens. The $128$k numbers
are differences in local modelling under long-context training, and the decay's gain is the gain of
a local inductive bias. Fed $512$k windows, four times the training length, the three constant-state
models show no degradation: their per-position loss in the $128$k to $256$k and $256$k to $512$k
buckets stays within the in-window spread (two windows; GLA $3.96$/$3.87$ against $3.95$ to $4.02$
inside, decayed Born $4.00$/$3.90$ against $4.00$ to $4.06$, plain Born $4.69$/$4.62$ against $4.63$
to $4.72$), so neither the gated nor the exact state drifts when run past the length it was trained
at.

\begin{table}[htbp]\centering\small
\caption{Training at context $131{,}072$ on PG-19 (8k byte-level BPE; shallow complex-stream net: $2$ blocks,
$E{=}256$, $4$ heads of $d{=}32$; $4000$ steps of $262$k tokens; one A100; seed $1000$): validation
nats/token by step, whole-model step time, and the context actually used, measured as the gap between the
full $128$k window and independent $4$k windows on the same tokens. Born runs the eager fp32 chunkwise
path (not the fused one); ``$+$decay'' is the fixed per-head $\gamma_h$ of Table~\ref{tab:mech} carried
exactly in the state; GLA is the reference layer (no rotary positions, $+0.8$M gate parameters);
softmax is FlashAttention-2 on $\mathrm{Re}\langle q,k\rangle$.}
\label{tab:ctx128k}
\setlength{\tabcolsep}{4pt}
\begin{tabular}{lcccccc}
\toprule
mixer & $1000$ & $2000$ & $3000$ & $4000$ & s/step & full $-$ 4k-window \\
\midrule
Born, plain      & $4.804$ & $4.649$ & $4.630$ & $4.565$ & $1.74$ & $+0.039$ \\
Born $+$ decay   & $4.341$ & $4.067$ & $3.977$ & $3.903$ & $1.73$ & $-0.008$ \\
GLA              & $4.323$ & $4.037$ & $3.901$ & $\mathbf{3.865}$ & $\mathbf{0.96}$ & $-0.011$ \\
GLA, complex amplitudes & $4.461$ & $4.201$ & $4.044$ & $4.013$ & $1.08$ & $-0.002$ \\
softmax (FA-2)   & $4.759$ & $4.389$ & $4.297$ & $4.218$ & $1.97$ & $-0.013$ \\
\bottomrule
\end{tabular}
\end{table}

\paragraph{How many Born layers, and where (setting C).} Replacing the Fourier mixer by Born
attention in $k$ of $8$ complex blocks (others left as parameter-free Bluestein mixers), validation
loss falls monotonically in the mean with $k$ (Table~\ref{tab:placement}; three seeds per row). A
single Born layer recovers roughly half of the $0{\to}8$ gain ($2.16\to1.95$ to $2.00$ of
$2.16\to1.78$); a second adds little beyond seed noise ($1.90{\pm}0.03$); the full stack is clearly
best ($1.78{\pm}0.05$, $0.12$ below the hybrid). The benefit therefore does not saturate after one
layer, and it does not accrue uniformly per layer either. Placement of a lone Born layer is not
significant: last against first is $1.95{\pm}0.03$ against $2.00{\pm}0.07$, inside the seed
variance. The robust effects are the first Born layer and the full stack; an early single Born layer
is not privileged, which argues against a design that embeds in the complex domain, measures once
and continues in the real domain, although one Born layer is a reasonable cheap operating point.

\begin{table}[htbp]\centering
\caption{Born-layer count/placement in the complex-stream network (char \texttt{tiny-shakespeare},
$8$ blocks; val nats/char at a $3000$-step probe, mean${\pm}$std over $3$ seeds for every row; lower
is better). The $2/8$ and $8/8$ rows agree with the independent three-seed probe of
\citet{crasmaru2026cnet} ($1.88{\pm}0.05$, $1.83{\pm}0.06$); the $0$ row is the $8$-block Bluestein
baseline (that work's $2.43$ was a $6$-block model).}
\label{tab:placement}
\begin{tabular}{lcc}
\toprule
Born blocks (of $8$) & placement & val (nats/char) \\
\midrule
$0$ (Bluestein only) & ---            & $2.16{\pm}0.03$ \\
$1$                  & first ($L_0$)  & $2.00{\pm}0.07$ \\
$1$                  & last ($L_7$)   & $1.95{\pm}0.03$ \\
$2$                  & $L_3,L_7$      & $1.90{\pm}0.03$ \\
$8$                  & all            & $1.78{\pm}0.05$ \\
\bottomrule
\end{tabular}
\end{table}

\section{Related Work}
\label{sec:related}
Linear attention via feature maps originates with \citet{katharopoulos2020transformers}; Performers
\cite{choromanski2021performers}, random-feature attention \cite{peng2021rfa}, and cosFormer
\cite{qin2022cosformer} design feature maps to approximate the softmax kernel. FlashAttention
\cite{dao2022flashattention} keeps the exact quadratic kernel but makes it IO-optimal. Fourier and
spectral token mixers \cite{leethorp2022fnet} remove content-based attention entirely.

\paragraph{Polynomial-kernel and higher-order linear attention.} The exactness our characterization
relies on is established prior work. \citet{polysketch} use the exact finite feature map of the
degree-$p$ polynomial kernel ($\langle x,y\rangle^p=\langle x^{\otimes p},y^{\otimes p}\rangle$) to
linearize attention, sketching it for large $p$; \citet{hla} give the exact second-order case as a
constant-state causal recurrence with associative-scan training, structurally identical to our
\S\ref{sec:linear} over the reals. Our role is to identify Born attention as the complex, degree-two
instance (density-matrix features); the linear form itself is not claimed as new.
Table~\ref{tab:compare} places the operator among these relatives. What is newly enabled is narrow:
(a) the same $64$ real channels give $1024$ exact features instead of the $2080$ of the real
degree-two kernel, halving the state at equal width, because the $U(1)$ phase is quotiented out;
(b) lift, state and rotary positions are one object, the density matrix, so the constant-state
decoder of \S\ref{sec:exp} carries RoPE exactly with no extra machinery; (c) the quantum reading
predicted the two mechanisms (decay, multi-copy sharpening) that the ablations confirmed. The
recurrence, the chunkwise form and the associative scan are inherited.

\begin{table}[htbp]\centering\small
\caption{Born attention among its closest relatives (per head; ``features'' is the feature count at
GPT-2's $64$ real channels per head; $d_v{=}64$; $T$ the context). ``Exact'' means the causal sums
are computed without approximation of the stated score. Rotary positions are exact for every
\emph{polynomial} feature map (Remark~\ref{rem:rope}); only nonlinear random-feature maps lose the
relative-position identity.}
\label{tab:compare}
\setlength{\tabcolsep}{4pt}
\resizebox{\textwidth}{!}{\begin{tabular}{@{}llccll@{}}
\toprule
method & score & exact & features & state per head & rotary positions \\
\midrule
softmax / FlashAttention-2 \citep{dao2022flashattention} & $\exp(\langle q,k\rangle/\sqrt{d_h})$ & yes ($O(T^2)$) & none finite & $2d_vT$ cache & exact \\
Performer / RFA \citep{choromanski2021performers,peng2021rfa} & $\exp$ via $m$ random features & no & $m$ & $m(d_v{+}1)$ & approximate \\
PolySketchFormer \citep{polysketch} & $(q\!\cdot\!k)^p$, sketched & $p{=}2$ unsketched & $2080$ ($p{=}2$) or sketch $r$ & $r(d_v{+}1)$ & exact unsketched \\
Higher-order linear attn.\ \citep{hla} & second-order prefix statistics & yes & second order in $d_h$ & constant in $T$ & not discussed \\
Gated linear attention \citep{gla} & $q\!\cdot\!k$, per-dim.\ forget gate & different operator & $64$ & $64\,d_v$ & gate carries position \\
Born (this paper) & $|\langle q,k\rangle|^2$, complex & yes & $1024$ ($d^2$, packed) & $d^2(d_v{+}1)$ & exact \\
\bottomrule
\end{tabular}}
\end{table}

\paragraph{Gated and retentive linear attention.} First-order recurrent models such as
RetNet~\citep{retnet} and gated linear attention~\citep{gla} keep a $d_h\times d_v$ state by
combining a degree-one inner product with fixed or data-dependent decay gates. Born attention pays a
$d^2\times d_v$ state for an exact degree-two Hermitian score, raising the score's feature rank from
$d_h$ to $d^2$ with no gating parameters and keeping rotary positions exact, and it remains
compatible with scalar per-head decay in the same chunkwise kernels (\S\ref{sec:exp}). The measured
price is in Tables~\ref{tab:prefill} and~\ref{tab:cstream}: $4.4\times$ the time of GLA from $16$k
on, and no quality advantage over it at context $1$k or $4$k.

\paragraph{Squared and complex attention, empirically.} The empirical picture for this specific
operator is not closed. Real degree-two attention $(q\!\cdot\!k)^2$ degrades at scale
(\citet{polysketch} report softmax parity only for degree $\ge 4$), and the real squared,
sign-invariant ``expressive attention'' of \citet{expressiveattention} is validated on synthetic
autoregressive tasks rather than language modeling. Complex-valued attention has been benchmarked by
\citet{phasecoherent}, with a cosine (real-part) score and gating rather than the squared magnitude;
that work reports that unnormalized complex attention stays near chance, consistent with the role
of Born's sum normalization. Quantum-inspired works compute normalized squared inner products on
small, often quantum-circuit, benchmarks. We did not find a controlled, parameter-matched benchmark
of the exact complex Born operator against softmax at language-model scale; that gap is the
empirical contribution of \S\ref{sec:exp}.

Born-rule attention itself was introduced in the complex-valued framework of \citet{crasmaru2026cnet},
which extends to content-based token mixing the Born-rule (squared-magnitude) read-out of
\citet{crasmaru2018dft}, where networks compute in the DFT (Hadamard) frequency domain. Concurrent
work studies closely related operators without the linear form: \citet{reinhardt2026} give a
quantum-circuit roadmap relating Born measurement to softmax on the probability simplex, and
\citet{nebli2026} build complex phase-state sequence models with quadratic Born-form scores to
$253$M parameters (relaxing a Born vocabulary head to a tied softmax). Both evaluate the scores in
$O(T^2)$ quadratic form; neither derives the exact $O(Td^2)$ density-matrix recurrence, the
$T^\star{=}d^2$ crossover, or the exact-RoPE property (\S\ref{sec:linear}). Learnable low-rank
polynomial sketches for linear attention remain an active direction~\cite{llops2026}, consistent
with \S\ref{sec:practice}.

\section{Limitations and Conclusion}
\paragraph{What the evidence supports, and what it does not.} It supports four statements.
(i) The quadratic and linear Born operators are algebraically equivalent and agree numerically to
$10^{-6}$ in fp32 and $10^{-3}$ through the fused bf16 path. (ii) The recurrent state is independent
of $T$ for fixed $d$, $d_v$: $d^2(d_v{+}1)$ reals per head (Appendix~\ref{app:state}). (iii) On one
A100 (and, within one octave, on an H100 PCIe), as a computational result only, the fused form
overtakes FlashAttention-2 between $16$k and $32$k tokens forward and near $64$k for training, the
streaming form by $11\times$ at $1$M, and gated linear attention, with $16\times$ fewer features,
stays $4.4\times$ faster than the fused form; at $d{=}64$ the crossover moves to $128$k and at
$d{=}128$ it does not occur (Table~\ref{tab:headdim}). (iv) Born attention's quality depends on its
surrounding representation and on forgetting: at $128$k a fixed decay in the state is worth $0.66$
nats, more than any difference between mixers. The evidence does not establish that Born attention
is a generally competitive replacement for softmax (it is size S, $3$ to $5$k steps, one to three
seeds, contexts $1$k to $128$k, the $128$k runs two blocks deep), that the complex representation is
the causal source of the complex-stream parity (two readings remain, \S\ref{sec:exp}), or that the
speedups transfer to larger heads, where $d^2$ grows and both crossovers move out
(Table~\ref{tab:state}). The sub-quadratic advantage is asymptotic: below $T^\star\approx d^2$ the
quadratic form is faster, FlashAttention pushes the wall-clock crossover beyond the FLOP crossover,
and the exact feature dimension grows with head dimension, which motivates low-rank compression
and reintroduces approximation.

\paragraph{The sharpness and state-size trade-off.} The experiments isolate one trade-off. Inside a
real-valued Transformer (setting~R), $p{=}1$ Born attention trails softmax, and the gap grows with
context through attention dilution (Table~\ref{tab:useful}). Amplitude-damping decay keeps the exact
$d^2{=}1024$ state, closes $30\%$ of the $1$k gap and $84\%$ of the $16$k gap (restoring the
$1$k-level gap at $16$k, at the price of retrieval beyond a few hundred tokens); closing $74\%$ at
$1$k needs the $p{=}2$ score $|\langle Q,K\rangle|^4$ (Table~\ref{tab:mech}), whose exact state is
$\rho^{\otimes2}$, $d^4\approx10^6$ features. A learned temperature is not a shortcut: under
sum-normalization the only temperature-like knob is the exponent itself. Two routes reconcile
softmax-level sharpness with a $d^2$-scale state: (a) sketch $\rho^{\otimes2}$ to rank $r\approx d^2$
with the polynomial sketches of \citet{polysketch}, an experiment rather than a derivation; or (b)
run the operator in a complex residual stream (setting~C), where multi-layer interference supplies
the sharpness at $p{=}1$: the matched comparison shows no gap at context $1$k and a quarter of the
real-stream gap at $4$k (Table~\ref{tab:cstream}). The linear form itself is not new
(\S\ref{sec:related}); what this work establishes is the density-matrix characterization ($O(Td^2)$
compute, $d^2(d_v{+}1)$ state, exact RoPE) and the measured boundaries of both regimes.

\appendix
\section{A character model on PG-19 with the native linear operator}
\label{app:pg19}
To exercise the source-framework implementation of \S\ref{sec:exp} on a real corpus at long
context, we trained a character-level model on PG-19~\cite{rae2020compressive} (pre-1919 Project
Gutenberg books) and sampled from it with the constant-state decoder. The numbers are those of a
small model trained for two hours; they are reported for completeness and reproducibility, not as a
benchmark result (published PG-19 byte-level models at ${\sim}1$B parameters reach ${\approx}1$ bit
per byte).

\paragraph{Data.} The first $1{,}200$ books of the training split in the official file order,
concatenated with a blank line between books: $472$M characters, $174$ distinct byte values; the
last $10\%$ of the stream is held out as the training-time validation set. The $50$-book official
validation split is used only for the final score.

\paragraph{Architecture.} The language model of the source framework's \texttt{dp\_shakespeare}
example, all blocks Born: byte embedding ($174\times256$ complex) plus a learned positional table
($4096\times256$), then $6$ pre-norm blocks of [\texttt{TokenNorm} $\to$ complex GELU $\to$
$Q,K,V$ projections ($256\to128$ complex each) $\to$ RoPE on $Q,K$ (per-head ladder) $\to$ Born
attention with $4$ heads of $32$ complex dims in the chunkwise linear mode (chunk $512$) $\to$
output projection ($128\to256$) $\to$ residual $\to$ \texttt{TokenNorm} $\to$ FFN $256\to1024\to256$
with complex GELU $\to$ residual], a final \texttt{TokenNorm}, a $256\to174$ read-out and the
per-position Born-rule cross-entropy. $5.07$M complex parameters ($3.93$M in the blocks, $1.05$M
positional, $0.09$M embedding and read-out), i.e.\ $10.1$M real numbers, a $41$~MB checkpoint.

\paragraph{Training.} Context $4096$ characters, global batch $32$ ($4$ per GPU, $131$k characters
per step) on $8\times$A100-40GB in the framework's data-parallel mode (one process per GPU, NCCL
all-reduce), $10{,}000$ steps ($1.3$B characters, about three passes over the subset), Adam with
peak learning rate $10^{-3}$ (warm-up then cosine), gradient clipping $0.5$, Born-loss floor
$\varepsilon=10^{-3}$, FP32 complex throughout, no dropout. $0.82$~s per step, $29$~GB per GPU,
$2.3$~h wall-clock. The quadratic kernel does not fit this configuration (Table~\ref{tab:cnet_linear}).

\begin{table}[htbp]\centering\small
\caption{PG-19 character model: validation loss (nats/char, held-out $10\%$ of the training stream)
by step. Chance is $\ln 174=5.16$.}
\label{tab:pg19}
\setlength{\tabcolsep}{4pt}
\begin{tabular}{rccccccccccc}
\toprule
step & 500 & 1000 & 2000 & 3000 & 4000 & 5000 & 6000 & 7000 & 8000 & 9000 & 10000 \\
\midrule
val & 2.486 & 2.345 & 2.016 & 1.814 & 1.650 & 1.523 & 1.407 & 1.362 & 1.304 & 1.312 & 1.300 \\
\bottomrule
\end{tabular}
\end{table}

\paragraph{Speed.} Training: $0.82$~s per step of $131$k characters, i.e.\ $160$k characters per
second across the eight GPUs ($20$k per GPU) at $99$ to $100\%$ GPU utilisation with the CPU idle,
FP32 complex with exact (non-TF32) GEMMs. From Table~\ref{tab:cnet_linear} the six linear attention
layers account for roughly $470$ of the $820$~ms; the quadratic kernel does not fit this
configuration, and at context $1024$ it is $6.4\times$ slower per whole step. The same operator in
the PyTorch trainer of \S\ref{sec:exp} runs about $3\times$ faster per token (bf16 projections) and
FlashAttention softmax about $10\times$; those are precision and fusion gaps, not operator gaps
(\S\ref{sec:exp}). Generation: with the constant-state decoder on $8$ CPU threads the final
checkpoint produces $30$ characters per second at a per-character cost that does not depend on the
position, against $0.03$ ($34$~s per character) for the generator that recomputes the full
$4096$-character window per token. On this checkpoint the attention state could run indefinitely,
but the learned positional table has $4096$ rows, so past that point the generator re-prefills from
the last $2048$ characters (a sliding window, paid once per $2048$ characters rather than per
character); a RoPE-only model does not need it.

\paragraph{Result.} Training-time validation $1.300$ nats/char at step $10{,}000$ ($1.286$ on the
final, larger validation pass at the end of training; training loss $1.278$, so no overfitting over
three passes). On the official
validation split, scored with the constant-state decoder in consecutive $4096$-character windows
(state and positions reset at each window boundary, the first character of a window unscored) over
$1.2$M characters sampled across the $50$ books: $1.349$ nats/char $=$
$1.95$ bits per byte. The decoder reproduces the fixed-window model's distribution to
$7\times10^{-6}$ on this checkpoint.

\begin{table}[t]\centering\footnotesize
\caption{PG-19 test partition in $5{,}242{,}880$-byte windows (eight windows, state reset at each window boundary),
bits per byte on the same partition, window length and metric as the MBLM $5$M-context configuration~\cite{mblm}.
The two models of this appendix share recipe, data, seed and budget and differ only in the mixer. MBLM's
short-context configurations ($1.24$ at $98$k on $200$~GB) are not what is compared.}
\label{tab:mblm}
\setlength{\tabcolsep}{2.5pt}
\begin{tabular}{lccc}
\toprule
 & MBLM ($5$M context) & linear Born $+$ decay & gated complex mixer \\
\midrule
test bits per byte (range per window) & $2.448$ & $\mathbf{1.656}$ ($1.60$--$1.79$) & $1.700$ ($1.64$--$1.84$) \\
validation, $5$M windows / $4$k resets & --- & $1.690$ / $1.696$ & $1.732$ / $1.736$ \\
best held-out loss, training (nats/char) & --- & $1.121$ & $1.148$ \\
parameters               & $350$M & $4.03$M complex ($8.06$M real) & same \\
training bytes           & $100$~GB, full corpus & $0.49$~GB, $1{,}200$ books & same \\
hardware, time           & $1\times$A100, $15$~h & $1\times$GH200, $2.4$~h & $1\times$GH200, $2.1$~h \\
state per head           & $5$M-byte context & $d^2(d_v{+}1)$, constant & $d_h^2$, constant \\
scoring                  & $5$M-byte context & \multicolumn{2}{c}{$1{,}280$ carried $4$k forwards per window} \\
\bottomrule
\end{tabular}
\end{table}

\paragraph{Streaming the test partition in $5$M-byte windows.} The MBLM hierarchy~\cite{mblm} (a
Mamba-2 stage over two Transformer stages, dimension $256$, $350$M parameters) reports $2.448$ bits
per byte on the PG-19 test partition when trained and evaluated with a $5{,}242{,}880$-byte context
($100$~GB of PG-19 bytes, $15$~h on one A100). A constant-state model needs no hierarchy for that
window. We trained two byte models with the recipe above but without the learned positional table
(RoPE only, so the streaming twin is not bound to $N$): $E{=}256$, six blocks, four heads, $4.03$M
complex parameters, batch $8$ at $N{=}4096$ bytes, $15{,}000$ steps ($0.49$~GB of the same $1{,}200$
books, on one GH200), one with linear Born attention and the fixed per-head decay of
Table~\ref{tab:mech} carried in its state ($2.4$~h, best held-out loss $1.121$ nats/char) and one
with the gated complex mixer of \S\ref{sec:exp} ($2.1$~h, $1.148$). Without the positional table the
decayed Born model is ahead of the gated one at every checkpoint, the reverse of the order the two
mixers showed with the table at the single-GPU budget above. Each model was scored on the test
partition ($100$ books, $41.3$~MB) in consecutive $5{,}242{,}880$-byte windows, each one unbroken
constant-state pass ($1{,}280$ GPU forwards of $4{,}096$ bytes with the state carried between them
and RoPE at the absolute byte position; state reset only at a window boundary): $1.656$ bits per
byte for decayed Born ($1.148$ nats; $1.60$ to $1.79$ per window) and $1.700$ for the gated mixer
($1.178$ nats; $1.64$ to $1.84$ per window; Table~\ref{tab:mblm}). The GPU pass reproduces the
one-byte-at-a-time CPU decoder exactly for the gated model on the prefixes where both were run, and
to within $0.1\%$ of the summed loss for the Born model, where the fp32 chunkwise kernel accumulates
the $d^2$ features and the normalizer in a different order. The $16$ test bytes outside the models'
$174$-byte vocabulary are charged $8$ bits each and the $1{,}520$ trailing bytes of the partial last
window are dropped. On the validation partition the two models score $1.690$ and $1.732$ bits per
byte in $5$M-byte windows against $1.696$ and $1.736$ with the state reset every $4{,}096$ bytes:
the carried state neither drifts over five million bytes nor adds much beyond the training context,
consistent with the $128$k probes of \S\ref{sec:exp}. Against the $2.448$ of the hierarchical stack
the decayed Born model is $0.79$ bits per byte lower with $1/40$ of the parameters and $1/200$ of
the training bytes. It is a comparison at the window that stack was built for, not at its
short-context strength ($1.24$ at a $98$k context on $200$~GB).

\paragraph{Sample.} Temperature $0.8$, prompt in bold, $800$ characters, unedited:
\begin{quote}\small\ttfamily\raggedright
\textbf{CHAPTER I.}

\textbf{It was a cold, bright morning in the spring of the year, and the old house stood silent among the elms. The doctor had not yet come down, and Margaret, who had risen early, was walking in the garden with a book she did not read.}

And then, about the great and should glance, have looked pounds! When he and he drifting the deer did the first distressed that Griem gradually say, and usually come to her fine body upon the hedge-friends with some very knees after a very saving myself with indulgent, to a hole room soldiers. Her pasture, was not yet beautiful there at any fire time to have sent her on her merry little soaked and upon a pretty five and the ground of business, however; then he replied. The window was a personal granted and pipe and the figures and still the good, she said, "I should not just along them better to think me a long along they understand the share incident more than the ballant was sent a long persecute trial of the snow after they got a forest time to his fervene was surrounded to ac
\end{quote}

\section{Decode state versus head geometry}
\label{app:state}
The constant state is $d^2(d_v{+}1)$ reals per head with packed Hermitian features ($2d^2(d_v{+}1)$
in the unpacked real-block form used for the compiled decoder of Table~\ref{tab:decode}, which is why
that table reads $6.4$~MB rather than $3.2$), hence $B\,H\,d^2(d_v{+}1)$ per layer at batch $B$ and
$H$ heads, times the bytes per element. A bf16 key/value cache costs $4Hd_v$ bytes per token and
layer (real width $2d{=}d_v$ for keys), so the state equals the cache at a context of
$T_{\mathrm{mem}}=d^2(d_v{+}1)\,b_s/(4d_v)\approx d^2 b_s/4$ tokens for $b_s$ bytes per state
element: about $d^2$ tokens for an fp32 state against a bf16 cache, $d^2/2$ at equal precision, and
independent of batch size and head count, since both sides scale with $BH$. Table~\ref{tab:state}
evaluates this for three head geometries: the state is economical where it is measured (GPT-2
small) and at the $7$B-class geometry, and the break-even context grows as $d^2$, the same growth
that moves the compute crossover of \S\ref{sec:complexity}.

\begin{table}[htbp]\centering\small
\caption{Per-layer decode state (batch $1$) against the bf16 key/value cache for three head
geometries; $T_{\mathrm{mem}}$ is the context at which the cache reaches the state size.}
\label{tab:state}
\resizebox{\textwidth}{!}{\begin{tabular}{@{}lccccccc@{}}
\toprule
geometry & $H$ & $d$ & $d_v$ & state fp32 / bf16 (MB) & cache (KB/token) & $T_{\mathrm{mem}}$ fp32 & $T_{\mathrm{mem}}$ bf16 \\
\midrule
GPT-2 small ($64$-real heads) & $12$ & $32$ & $64$ & $3.2$ / $1.6$ & $3.1$ & $1.0$k & $0.5$k \\
$7$B-class ($128$-real heads) & $32$ & $64$ & $128$ & $67.6$ / $33.8$ & $16.4$ & $4.1$k & $2.1$k \\
$256$-real heads & $8$ & $128$ & $256$ & $134.7$ / $67.4$ & $8.2$ & $16.4$k & $8.2$k \\
\bottomrule
\end{tabular}}
\end{table}

The time side moves with the state. Table~\ref{tab:headdim} repeats the prefill measurement of
Table~\ref{tab:prefill} at three head geometries with the fused Born path, FlashAttention-2 and GLA.
At $d{=}32$ ($d^2{=}1024$) the forward crossover against FlashAttention-2 lies between $16$k and
$32$k; at $d{=}64$ ($4096$ features) it moves to $128$k and a training step no longer fits in $40$~GB
beyond $32$k; at $d{=}128$ ($16{,}384$ features) there is no crossover up to $32$k and the forward
does not fit beyond it. GLA's lead over the fused form grows from $4$ to $5\times$ to $19\times$ to
$50\times$ across the same geometries. Exact Born attention is therefore a small-head-dimension
operator: attractive at $d{\le}32$, marginal at $d{=}64$, and not competitive at $d{=}128$. On an
H100 PCIe (80~GB) the same sweep gives the same ordering, with the $d{=}64$ forward crossover
between $64$k and $128$k and a training step fitting up to $64$k.

\begin{table}[htbp]\centering\small
\caption{Head-dimension sensitivity of the prefill crossover (one layer, batch $1$, A100-40GB, bf16;
forward ms per layer; fused Born = Triton lift + chunk kernel; $d_v{=}2d$ real). OOM: does not fit in $40$~GB.}
\label{tab:headdim}
\setlength{\tabcolsep}{4pt}
\resizebox{\textwidth}{!}{\begin{tabular}{@{}llrrrrrrr@{}}
\toprule
geometry & $T$ & Born fwd & FA-2 fwd & GLA fwd & Born/FA-2 & Born/GLA & Born f+b & FA-2 f+b \\
\midrule
$12\times d{=}32$ ($d^2{=}1024$) & $16$k & $3.6$ & $2.5$ & $0.9$ & $1.43\times$ & $3.8\times$ & $34$ & $9.5$ \\
 & $32$k & $7.5$ & $9.3$ & $1.8$ & $0.80\times$ & $4.2\times$ & $72$ & $35$ \\
 & $128$k & $33.8$ & $144$ & $7.4$ & $0.23\times$ & $4.6\times$ & $299$ & $537$ \\
$8\times d{=}64$ ($4096$) & $16$k & $19.6$ & $3.0$ & $1.1$ & $6.5\times$ & $18\times$ & $227$ & $11$ \\
 & $32$k & $40.6$ & $10.9$ & $2.2$ & $3.7\times$ & $19\times$ & $457$ & $41$ \\
 & $128$k & $168$ & $167$ & $9.0$ & $1.01\times$ & $19\times$ & OOM & $623$ \\
$4\times d{=}128$ ($16{,}384$) & $4$k & $17.4$ & $0.34$ & $0.7$ & $51\times$ & $25\times$ & $2114$ & $1.3$ \\
 & $32$k & $143$ & $11.6$ & $2.8$ & $12\times$ & $52\times$ & OOM & $49$ \\
 & $64$k & OOM & $44$ & $5.7$ & --- & --- & OOM & $191$ \\
\bottomrule
\end{tabular}}
\end{table}

\section{Reproducibility}
\label{app:repro}
\paragraph{Hardware.} PyTorch measurements and training: single A100-SXM4-40GB GPUs of an eight-GPU
node (prefill, decode and the real- and complex-stream training runs use one GPU each; the $16$k
runs micro-batch $1$; the PG-19 model all eight). The fused and GLA benchmarks: a separate single
A100-SXM4-40GB. The $11$~GB sweep: a GTX 1080 Ti (CUDA 11.3). The Hopper repeat of the prefill, GLA and head-dimension
sweeps (\S\ref{sec:exp}, Appendix~\ref{app:state}): one H100 PCIe 80~GB. The $5$M-byte-window byte models and their scoring (Appendix~\ref{app:pg19}): one GH200 ($96$~GB, \code{sm\_90} build).
\paragraph{Software.} PyTorch 2.7.0 (CUDA 12.8 wheels), Triton 3.3, flash-linear-attention 0.5.2;
FlashAttention-3 v3.0.1 built from source on the H100.
The source framework is C++/CUDA compiled with \code{nvcc} for \code{sm\_80} (\code{sm\_90} on the GH200), fp32 throughout with
non-TF32 (pedantic) cuBLAS GEMMs and strided-batched GEMMs for the linear state.
\paragraph{Timing.} Prefill and decode: mean of $5$ iterations after $2$ warm-ups, device-synchronized,
batch $1$, one layer at the GPT-2-small head geometry ($12$ heads, $d{=}32$ complex, $d_v{=}64$);
forward-plus-backward: $3$ after $2$; peak memory is the allocator high-water mark, reset per
configuration; the compiled decode step runs under CUDA graphs (\code{torch.compile}, reduce-overhead
mode); FlashAttention-2 is \code{scaled\_dot\_product\_attention} in bf16 with \code{is\_causal};
streaming prefill uses $16$k superblocks, chunk $512$ and a carried state.
\paragraph{Data and training.} WikiText-103 tokenized with the GPT-2 BPE (\code{tiktoken}) into
train/validation bins; size S of the training script ($43$M parameters, six layers); $262{,}144$
tokens per optimizer step, AdamW ($\beta_2{=}0.95$), peak learning rate $6{\times}10^{-4}$ with
$2000$ warm-up steps and cosine decay to a tenth, weight decay $0.1$, gradient clip $1.0$, dropout
$0.1$, bf16 autocast; the $16$k runs use chunk $512$. Seeds: $1000$ for single-seed rows,
$1000$/$1001$/$1002$ for the three-seed rows (Table~\ref{tab:mech}, the key-norm comparison and the
placement sweep); Tables~\ref{tab:useful} and~\ref{tab:cstream}, the training twins and the
source-framework sweep are single-seed. PG-19: Appendix~\ref{app:pg19}.
{\sloppy
\paragraph{Scripts.} \path{bench_linear.py} (equivalence check, eager prefill and decode),
\path{bench_prod.py} (FlashAttention-2 baselines, compiled decode), \path{bench_1m.py} (streaming
prefill to $1$M), \path{bench_kr.py} (the Khatri--Rao attempt), \path{fused/born_triton.py},
\path{born_fla.py}, \path{bench_fused.py}, \path{bench_gla.py} (Triton lift, FLA wrapper, the fused
and GLA sweeps, with their A100 logs); \path{prepare_wt103.py}, \path{train_wt103.py} (settings R and
C via \path{--stream}; mixers via \path{--attn}/\path{--cattn}; \path{--born_linear}, \path{--decay},
\path{--born_pow}, \path{--qk_norm}), \path{cnet_torch.py}, \path{eval_ctx.py} (full-window versus
independent-window and repeated-passage evaluation); in the source framework
\path{test_bornattn_mh.cpp} (oracle tests), \path{bench_bornattn.cpp} (layer sweep),
\path{dp_shakespeare.cpp} (training) and \path{generate.cpp} (streaming decode, \path{-check}).\par}
\paragraph{Artifact.} The scripts and the A100 logs are in the authors' repository, released with this preprint.

\bibliographystyle{plainnat}
\bibliography{refs}

\end{document}